\documentclass[letterpaper]{article} 
\usepackage{algpseudocode}
\usepackage{amsmath}
\usepackage{amssymb}
\usepackage{amsthm}
\usepackage{multirow}
\usepackage{bm}
\usepackage{placeins}
\usepackage{tikz}
\usetikzlibrary{positioning,arrows.meta,fit}
\usepackage[preprint]{aaai2027}  
\usepackage[hyphens]{url}  
\usepackage{graphicx} 
\usepackage{natbib}  
\usepackage{caption} 
\usepackage{algorithm}

\usepackage{booktabs}
\usepackage{mathtools}
\usepackage{array}
\newcommand{\N}{[d]}
\newcommand{\one}{\mathbf 1}

\newcommand{\FSI}{\mathrm{FSI}}
\newcommand{\SII}{\mathrm{SII}}
\newcommand{\BII}{\mathrm{BII}}

\newcommand{\KSII}{k\text{-}\mathrm{SII}}
\DeclareMathOperator{\rank}{rank}

\newcounter{thmctr}
\newcounter{lemctr}
\newcounter{corctr}
\newcounter{propctr}
\newcounter{defctr}
\newcounter{assumctr}

\newenvironment{theorem}[1][]{%
  \refstepcounter{thmctr}%
  \par\medskip\noindent\textbf{Theorem \thethmctr\if\relax\detokenize{#1}\relax\else\ (#1)\fi.}\itshape\space}{\par\medskip}

\newenvironment{lemma}[1][]{%
  \refstepcounter{lemctr}%
  \par\medskip\noindent\textbf{Lemma \thelemctr\if\relax\detokenize{#1}\relax\else\ (#1)\fi.}\itshape\space}{\par\medskip}

\newenvironment{proposition}[1][]{%
  \refstepcounter{propctr}%
  \par\medskip\noindent\textbf{Proposition \thepropctr\if\relax\detokenize{#1}\relax\else\ (#1)\fi.}\itshape\space}{\par\medskip}

\newenvironment{definition}[1][]{%
  \refstepcounter{defctr}%
  \par\medskip\noindent\textbf{Definition \thedefctr\if\relax\detokenize{#1}\relax\else\ (#1)\fi.}\normalfont\space}{\par\medskip}

\newenvironment{remark}[1][]{%
  \par\medskip\noindent\textbf{Remark\if\relax\detokenize{#1}\relax\else\ (#1)\fi.}\normalfont\space}{\par\medskip}

\title{ReTRY: Reusable Tree Representations Yielding Explanations across Interaction Orders and Indices}
\author{Ungsik Kim, Wooseung Kang, Sangmin Choi, Suwon Lee\textsuperscript{*}}
\affiliations{Gyeongsang National University\\
\textsuperscript{*}Corresponding author}
\begin{document}
\maketitle

\begin{abstract}
Explaining tree ensembles often requires multiple interaction attributions across indices and orders. Each choice yields a different view and reveals structure that feature-wise scores alone cannot. To obtain such explanations, existing methods such as TreeSHAP-IQ and Quadrature-TreeSHAP must be rerun for each index and order. This approach results in redundant recomputation. To address this gap, we formalize the Compile--Query problem. In this problem, order- and index-independent computations are compiled into a reusable state. We propose ReTRY, which builds a compiled state of minimal dimension that is sufficient for queries over all cardinal interaction indices. Empirically, even including compilation, ReTRY matches the runtime of baselines on the first query and answers each later query in less than $1\,\mu s$.
\end{abstract}

\section{Introduction}
\label{sec:intro}

\newcommand{\conceptfigure}{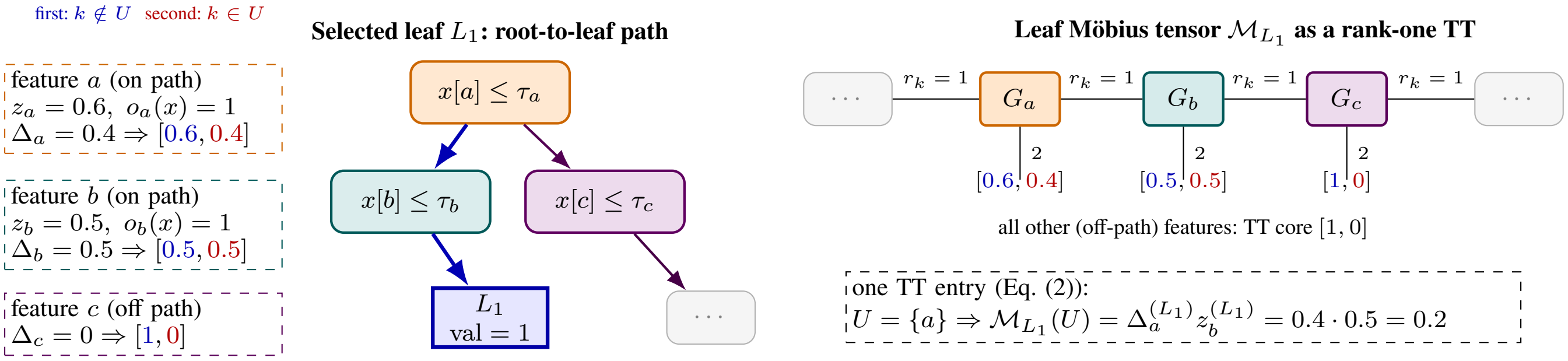
\begin{figure*}[!t]
\centering
\resizebox{\textwidth}{!}{%
\begin{tikzpicture}[x=1cm,y=0.75cm,
    split/.style={rectangle, draw, rounded corners, minimum width=18mm, minimum height=7mm, align=center, font=\fontsize{8}{9.5}\selectfont, inner sep=2pt},
    pathsplit/.style={split, fill=orange!18, draw=orange!80!black, thick},
    pathb/.style={split, fill=teal!14, draw=teal!70!black, thick},
    pathc/.style={split, fill=violet!14, draw=violet!75!black, thick},
    offsplit/.style={split, fill=gray!10, draw=gray!60, text=gray},
    ellipsis/.style={rectangle, draw=gray!60, rounded corners, fill=gray!8, text=gray, minimum width=10mm, minimum height=6mm, align=center, font=\fontsize{8}{9.5}\selectfont, inner sep=1pt},
    leaf/.style={rectangle, draw, minimum width=13mm, minimum height=6mm, align=center, font=\fontsize{8}{9.5}\selectfont, inner sep=2pt},
    pathleaf/.style={leaf, fill=blue!10, draw=blue!65!black, very thick},
    edge/.style={-Latex, thick},
    pathedge/.style={-Latex, very thick, draw=blue!70!black},
    edgebox/.style={rectangle, draw, dashed, align=left, font=\fontsize{8}{9.5}\selectfont, inner sep=2pt},
    core/.style={rectangle, rounded corners=2pt, draw, thick, minimum width=9mm, minimum height=6mm, align=center, font=\fontsize{8}{9.5}\selectfont, inner sep=2pt},
    title/.style={font=\fontsize{8}{9.5}\selectfont\bfseries}
]
\node[title] at (2.20,9.35) {Selected leaf $L_1$: root-to-leaf path};
\node[pathsplit] (r) at (2.20,8.45) {$x[a]\le\tau_a$};
\node[pathb] (q) at (1.30,6.80) {$x[b]\le\tau_b$};
\node[pathc] (off1) at (3.50,6.80) {$x[c]\le\tau_c$};
\node[pathleaf] (L) at (2.20,5.05) {$L_1$\\$\mathrm{val}=1$};
\node[ellipsis] (off2) at (4.70,5.05) {$\cdots$};
\draw[pathedge] (r) -- (q);
\draw[edge, draw=violet!65!black] (r) -- (off1);
\draw[pathedge] (q) -- (L);
\draw[edge, draw=violet!55!black] (off1) -- (off2);
  \node[font=\fontsize{6}{7.2}\selectfont, align=center] at (-1.65,9.65)
  {\textcolor{blue!70!black}{first: $k\notin U$}\hspace{4pt}\textcolor{red!70!black}{second: $k\in U$}};
\node[edgebox, font=\fontsize{8}{9.6}\selectfont, draw=orange!80!black, anchor=east, text width=3.0cm] at (-0.15,8.20) {feature $a$ (on path)\\[-1pt]
  $z_a=0.6,\ o_a(x)=1$\\[-1pt]
  $\Delta_a=0.4\Rightarrow[\textcolor{blue!70!black}{0.6},\textcolor{red!70!black}{0.4}]$};
\node[edgebox, font=\fontsize{8}{9.6}\selectfont, draw=teal!70!black, anchor=east, text width=3.0cm] at (-0.15,6.45) {feature $b$ (on path)\\[-1pt]
  $z_b=0.5,\ o_b(x)=1$\\[-1pt]
  $\Delta_b=0.5\Rightarrow[\textcolor{blue!70!black}{0.5},\textcolor{red!70!black}{0.5}]$};
\node[edgebox, font=\fontsize{8}{9.6}\selectfont, draw=violet!70!black, anchor=east, text width=3.0cm] at (-0.15,4.95) {feature $c$ (off path)\\[-1pt]
  $\Delta_c=0\Rightarrow[\textcolor{blue!70!black}{1},\textcolor{red!70!black}{0}]$};

\node[title] at (10.75,9.35) {Leaf M\"obius tensor $\mathcal M_{L_1}$ as a rank-one TT};
\node[ellipsis] (tl) at (6.25,8.35) {$\cdots$};
\node[core, draw=orange!80!black, fill=orange!20] (ga) at (8.20,8.35) {$G_a$};
\node[core, draw=teal!70!black, fill=teal!16] (gb) at (10.05,8.35) {$G_b$};
\node[core, draw=violet!70!black, fill=violet!14] (gc) at (11.90,8.35) {$G_c$};
\node[ellipsis] (tr) at (13.85,8.35) {$\cdots$};
\draw[-] (tl) -- node[above, font=\fontsize{6}{7.2}\selectfont] {$r_k=1$} (ga);
\draw[-] (ga) -- node[above, font=\fontsize{6}{7.2}\selectfont] {$r_k=1$} (gb);
\draw[-] (gb) -- node[above, font=\fontsize{6}{7.2}\selectfont] {$r_k=1$} (gc);
\draw[-] (gc) -- node[above, font=\fontsize{6}{7.2}\selectfont] {$r_k=1$} (tr);
\draw[-] (ga.south) -- ++(0,-0.80) node[midway, right, font=\fontsize{6}{7.2}\selectfont] {$2$};
\draw[-] (gb.south) -- ++(0,-0.80) node[midway, right, font=\fontsize{6}{7.2}\selectfont] {$2$};
\draw[-] (gc.south) -- ++(0,-0.80) node[midway, right, font=\fontsize{6}{7.2}\selectfont] {$2$};
\node[font=\fontsize{7}{8.4}\selectfont] at (8.20,7.10) {$[\textcolor{blue!70!black}{0.6},\textcolor{red!70!black}{0.4}]$};
\node[font=\fontsize{7}{8.4}\selectfont] at (10.05,7.10) {$[\textcolor{blue!70!black}{0.5},\textcolor{red!70!black}{0.5}]$};
\node[font=\fontsize{7}{8.4}\selectfont] at (11.90,7.10) {$[\textcolor{blue!70!black}{1},\textcolor{red!70!black}{0}]$};
\node[font=\fontsize{7}{8.4}\selectfont, text=black, align=center] at (10.05,6.40) {all other (off-path) features: TT core $[1,0]$};

\node[edgebox, text width=7.5cm, anchor=north] at (10.05,5.75) {one TT entry (Eq.~\eqref{eq:leaf-tt}):\\[-1pt]$U=\{a\}\Rightarrow\mathcal M_{L_1}(U)=\Delta_a^{(L_1)}z_b^{(L_1)}=0.4\cdot0.5=0.2$};
\end{tikzpicture}
}
\caption{Leaf $L_1$ shown as a selected tree path (left) and as the rank-one TT of its leaf M\"obius tensor $\mathcal M_{L_1}$ (right). Colors identify each path feature with its TT core $[z_k^{(L_1)},\Delta_k^{(L_1)}(x)]$; every feature off the path of $L_1$ contributes the TT core $[1,0]$. The dashed box evaluates one tensor entry, indexed by a M\"obius superset $U$, via Eq.~\eqref{eq:leaf-tt}.}
\label{fig:concept}
\end{figure*}}

Tree ensembles remain the dominant choice for tabular prediction, but their predictions often depend on conjunctions of features rather than on individual features~\citep{shwartz2022tabular,grinsztajn2022tree,muschalik2024treeshapiq}. 
For example, TreeSHAP-IQ showed on the California Housing dataset that a substantial share of latitude's importance arises from the latitude$\times$longitude interaction. 
This suggests that the model predicts house prices by using their combination to identify high-value locations~\citep{muschalik2024treeshapiq}. 
Feature-wise explanation~\citep{shapley1953value,lundberg2017shap} does not capture interactions; it flattens this conjunction into separate scores, yielding only a fragmentary understanding rather than a complete, deep view of the model.
Tree ensemble explanations consequently need interaction summaries that preserve this joint structure.

The Faithful Shapley Interaction Index (FSI)~\citep{tsai2023faithshap}, the Shapley Interaction Index (SII)~\citep{grabisch1999axiomatic}, the $k$-Shapley Interaction Index ($k$-SII)~\citep{bordt2023gam}, the Banzhaf Interaction Index (BII)~\citep{banzhaf1965weighted}, and the Shapley--Taylor Interaction Index (STII)~\citep{sundararajan2020shapley} are members of the interaction family of cardinal interaction indices (CIIs)~\citep{fujimoto2006axiomatic,fumagalli2023shapiq}.
Practitioners routinely compare several members for the same instance and inspect their disagreements, often resolving them ad hoc~\citep{krishna2022disagreement}. Such comparison is a standard first step in model debugging~\citep{kumaretal2020problems}; recent analyses trace much of the disagreement to how methods redistribute feature interactions~\citep{laberge2024tackling}. The shapiq library enables the comparison. This supports explanation of tree models and twenty interaction indices~\citep{muschalik2024shapiq}. Yet TreeSHAP-IQ~\citep{muschalik2024treeshapiq} in the shapiq library and subsequent works waste shared computation; existing methods recompute whenever the index or interaction order changes.

To address this redundant computation, there are two na\"ive approaches. First, we can predefine the (index, order) combinations for which we want to output explanations and compute them in parallel. However, any additional explanation suggested by prior results requires recomputation. Second, we can store the interaction coefficients of the feature power set --- the Full M\"obius table --- in anticipation of later explanations, but this state grows exponentially.

We formulate this problem as the Compile--Query Problem, which eliminates redundant computation across explanations once an initial explanation has been generated. ReTRY characterizes the minimal information a tree explanation must retain to answer any cardinal interaction index or order chosen later --- a single cardinality-gap vector per output --- and proves this state dimension-minimal (Proposition~\ref{prop:summary-dimension}). As a result, it outputs later explanations in less than $1\,\mu\mathrm{s}$ per query (Tables~\ref{tab:single-thread-runtime}--\ref{tab:global-cohort-runtime}) using a single operation --- multiplying weights against the compiled state.

In the Compile--Query Problem, while the speed of later queries is important, the most critical factors are the memory usage of the compiled state and the speed of the first explanation generation. First-query speed matters because slow compilation forces users to weigh a trade-off between a compile--query method and a one-shot method such as TreeSHAP-IQ.

Deferring the weight contraction alone, however, yields neither a
compact state nor a fast first explanation. Three obstacles must be resolved for the compiled state to be useful.
First, a query may ask about any subset of features, and the number of
subsets grows combinatorially with the number of features; ReTRY solves this by storing only those activated by actual decision paths (Proposition~\ref{prop:active-path-exactness}).
Second, a na\"ive compiler would handle each subset separately,
rescanning every leaf once per subset and thus recreating the very
redundancy we set out to remove; ReTRY covers all subsets in a single
pass over each decision path (Section~\ref{sec:path-polynomial}).
Third, the state itself could still waste memory; a lower bound proves
it does not: any state that answers every index and order exactly must
be at least as large (Proposition~\ref{prop:summary-dimension}).

Empirically, ReTRY's first explanation is nearly on par with state-of-the-art tree methods~\citep{muschalik2024treeshapiq,wettenstein2026quadrature}, while every later query avoids tree traversal entirely (Section~\ref{sec:experiments}; additional results are provided in the Appendix).

\conceptfigure

\section{Related Work}
\label{sec:related-work}

\paragraph{Exact tree methods.}
Exact tree explanation methods fall into two categories. Broad-coverage methods compute general cardinal interaction indices (CIIs) of arbitrary order via polynomial recurrences over tree paths~\citep{yu2022linear,muschalik2024treeshapiq}, whereas target-specific methods accelerate a fixed family such as Shapley values, Banzhaf values, pairwise interactions, probabilistic singleton values, or any-order SII~\citep{yang2021fast,mitchell2022gputreeshap,nadel2026woodelf,li2026treegrad,wettenstein2026quadrature}. Despite these differences, both categories evaluate explanations in a \emph{query-specific} manner: the interaction index and order must be fixed before traversal because the corresponding cardinality-weight table is contracted during tree traversal. Consequently, changing either the interaction index or the interaction order requires revisiting the trees. ReTRY instead separates compilation from querying by storing an index-independent cardinality-gap state, allowing arbitrary CII weight tables and interaction orders to be applied after compilation without further traversal. In particular, TreeGrad-Ranker's order-one polynomial recoding~\citep{li2026treegrad} is linearly equivalent to our singleton state $\mathbf{H}_{\{k\}}$, but also yields only a contracted explanation rather than a reusable compiled state.

\paragraph{Approximate, surrogate, and tensor-network methods.}
Other lines of work relax different aspects of the explanation problem. Model-agnostic estimators approximate interaction values from sampled coalitions~\citep{covert2021improving,fumagalli2023shapiq,kolpaczki2024kernelshapiq,kolpaczki2024svarmiq,fumagalli2026polyshap}; surrogate methods compute exact explanations only for a fitted proxy rather than the original tree ensemble~\citep{heidari2026tnshap,thies2026proxyshap}; and tensor-network methods provide tractable exact explanations for other model classes~\citep{marzouk2025shaptn,hasegawa2025itshap}. These approaches trade off exactness, fidelity to the original ensemble, or direct applicability to trees. ReTRY remains exact on the original tree ensemble and, unlike these alternatives, exposes a reusable compiled state for later queries. From a tensor-network perspective, ReTRY leaves the final cardinality bond uncontracted, so different interaction indices are obtained by supplying the corresponding weight table only at query time.

\section{Background and Problem Setup}
\label{sec:background}

We begin with the CII, a general form that encompasses several interaction indices~\citep{fujimoto2006axiomatic,fumagalli2023shapiq}. Shapley-based CIIs generalize the Shapley value~\citep{shapley1953value}: at interaction order one, they reduce to it exactly.

\begin{definition}[Cardinal Interaction Index]
\label{def:cardinal-mobius-index}
Write $[d]=\{1,\ldots,d\}$ for the feature set, let $v:2^{[d]}\to\mathbb{R}$ be a coalition value function, and write
$m(U):=\sum_{T\subseteq U}(-1)^{|U|-|T|}v(T)$ for its M\"obius coefficient~\citep{harsanyi1963bargaining,rota1964foundations}. Fix an interaction order $\ell$. For a requested subset $S$ with $s:=|S|\le\ell$, define
\begin{equation}
I_S^{\lambda_\ell}(v)=\sum_{U\supseteq S}
\lambda_\ell\bigl(s, u\bigr)m(U).
\label{eq:cardinal-mobius-index}
\end{equation}
$S$ denotes the requested interaction, which we also call the output because one coefficient is returned per such $S$; $T$ is a coalition evaluated by $v$, $U\supseteq S$ a contributing M\"obius superset, $s=|S|$ the output interaction order, and $u=|U\setminus S|$ the cardinality gap.
The cardinality-weight table $\lambda_\ell(s,u)$ specifies how an effect involving $u$ additional features is redistributed to an output of interaction order $s$, independently of the identities of those features.
\end{definition}


\begin{definition}[Path-Based Value Function~(Fig. \ref{fig:concept})]
\label{def:tree-value}
The path-based value function is the tree-specific form of the coalition value function \(v\)~\cite{lundberg2020treeshap}. 
For a tree with leaves $\mathcal{L}$ and instance $x$, $v(T)=\sum_{L\in\mathcal{L}}\mathrm{val}(L)\cdot P(L\mid T, x)$. 
The path probability is $P(L\mid T, x)=\prod_{k\in T}o_k^{(L)}(x)\prod_{k\notin T}z_k^{(L)}$~\citep{lundberg2020treeshap}, where the products range over features $k$. 
Observed features follow the decision path of the target instance \(x\), whereas unobserved features are marginalized over the background distribution.
Fix a leaf \(L\). If \(k \in T\), feature \(k\) is observed, and the path factor \(o_k^{(L)}(x)\) equals \(1\) if \(x\) follows the branches toward \(L\) on feature \(k\), and \(0\) otherwise. 
If \(k \notin T\), the branch outcome is unknown; thus, \(z_k^{(L)}\) denotes the probability under the background distribution of following the branches toward \(L\) on feature \(k\).
In Figure~\ref{fig:concept}, features \(a\) and \(b\) lie on the decision path of \(x\), so their observed path factors are both \(1\). By contrast, \(z_a^{(L_1)} = 0.6\) indicates that \(60\%\) of the background instances proceed toward leaf \(L_1\) on feature \(a\).
\end{definition}

\begin{definition}[Tensor Train]
Let $\mathcal X\in\mathbb R^{n_1\times\cdots\times n_d}$
be a $d$-way tensor. A tensor-train (TT) representation~\citep{oseledets2011tensor} of
$\mathcal X$ consists of core tensors $G_k\in\mathbb R^{r_{k-1}\times n_k\times r_k}$, $k=1,\ldots,d$, with boundary ranks $r_0=r_d=1$.
For a fixed physical index $i_k\in\{1,\ldots,n_k\}$,
the slice $G_k[:,i_k,:]\in\mathbb R^{r_{k-1}\times r_k}$ is a matrix. Each tensor entry is obtained by multiplying
these matrix slices along the shared indices:
\[
\mathcal X(i_1,\ldots,i_d)
=
G_1[:,i_1,:]\,
G_2[:,i_2,:]\cdots
G_d[:,i_d,:].
\]
Because $r_0=r_d=1$, the product is a scalar. The indices $i_k$ are called physical indices.
The shared indices of sizes $r_k$ are called bond indices, and their dimensions $r_k$ are the TT ranks. 
Figure~\ref{fig:concept} shows a tensor-train (TT) diagram. Each edge connecting adjacent cores \(G_k\) is a bond index, whereas each open leg is a physical index. The integer on an edge denotes the dimension of that index.
Contracting a bond means summing over its shared index.
\end{definition}
In the TT representation, we arrange the M\"obius coefficients $m(U)$ as a tensor $\mathcal{M}$ over subsets $U\subseteq[d]$, the M\"obius tensor.
The \(k\)-th physical mode is binary: $i_k=1$ if $k\in U$, and $0$ otherwise.

\medskip\noindent\textbf{The Compile--Query Problem.}
Given a tree ensemble, an instance $x$, and a compilation order $\ell$, construct a state from which the exact value $I_S^{\lambda_{\ell'}}(v)$ at any later query order $\ell' \le \ell$ can be evaluated without revisiting the trees, for any cardinality-weight table $\lambda_{\ell'}$ and every output $S$ with $|S| \le \ell'$.

\section{Method: ReTRY}
\label{sec:method}

\subsection{Leaf-wise TT Representation}
We now apply the TT representation to the M\"obius coefficients contributed by a single leaf.
We show that each leaf contribution factorizes across features and therefore admits a rank-one TT representation.

Fix a leaf $L$ and an instance $x$. Let $\mathcal F_L$ denote the set of features on the root-to-leaf path to $L$.
For each $k\in\mathcal F_L$, use the path factors $z_k^{(L)}$ and $o_k^{(L)}(x)$ from Definition~2, and define $\Delta_k^{(L)}(x) = o_k^{(L)}(x)-z_k^{(L)}.$
If $\Delta_k^{(L)}(x)=0$, observing feature $k$ does not change the contribution of this leaf $L$ (e.g., feature \(c\) in Figure~\ref{fig:concept}).
We therefore define the set of active-path features $\mathcal A_L(x) = \left\{ k\in\mathcal F_L: \Delta_k^{(L)}(x)\neq 0 \right\}$
and the corresponding leaf scale $\kappa_L(x)=\operatorname{val}(L)\prod_{k\in\mathcal F_L\setminus\mathcal A_L(x)}z_k^{(L)}$.
In TT representation, the leaf M\"obius tensor factorizes as
\begin{equation}
\label{eq:leaf-tt}
\begin{aligned}
&\mathcal{M}_L(U)=\\[-2pt]
&\mathbf{1}[U\subseteq A_L(x)]
\cdot\kappa_L(x)
\prod_{k\in A_L(x)\setminus U} z_k^{(L)}
\prod_{k\in U}\Delta_k^{(L)}(x)
\end{aligned}
\end{equation}

Figure~\ref{fig:concept} illustrates the computation of \(\mathcal{M}_L(U)\).
For each active feature $k\in\mathcal A_L(x)$, the TT core has shape
$1\times2\times1$ and is written compactly as $G_k^{(L)}=[z_k^{(L)},\Delta_k^{(L)}(x)]$.
Accordingly, the M\"obius tensor has TT-rank one.
Its first entry is selected when $k\notin U$, and its second entry when $k\in U$.
If $k\in\mathcal F_L\setminus\mathcal A_L(x)$, then $\Delta_k^{(L)}(x)=0$ and $[z_k^{(L)},0]=z_k^{(L)}[1,0]$.
The scalar $z_k^{(L)}$ has already been absorbed into $\kappa_L(x)$, so the remaining core is $[1,0]$.
In Figure~\ref{fig:concept}, feature c is the example.


The M\"obius tensor of the whole ensemble is the sum of its leaf tensors, $\mathcal M=\sum_{L\in\mathcal L}\mathcal M_L$. Linearity makes contracting this sum equivalent to contracting each leaf tensor independently and then summing the outputs.
By linearity, we need not form a global TT for \(\sum_L\mathcal{M}_L\).
Instead, we contract each leaf separately and sum the resulting contributions.
This avoids unnecessary growth of the TT rank and enables leaf-wise parallelism.
Even so, one source of redundancy remains.
As shown in Figure~\ref{fig:path-polynomial-reuse}(a), for every requested output \(S\), the same leaf TT cores are rescanned.

\FloatBarrier
\subsection{Path-Polynomial Contraction}
\label{sec:path-polynomial}
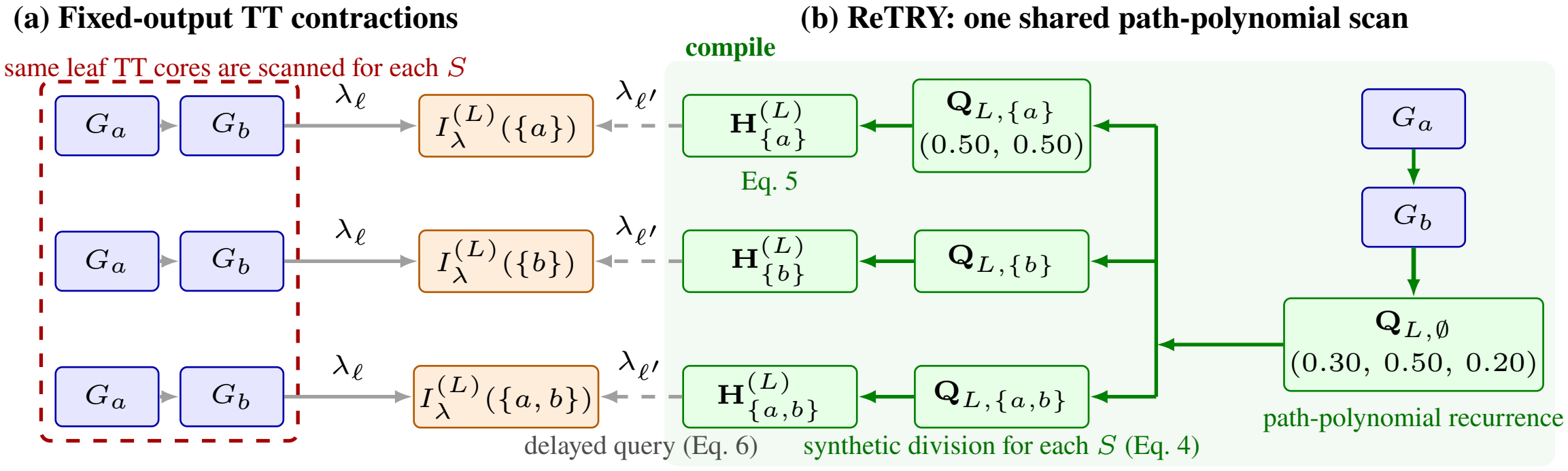
\begin{figure*}[!t]
\centering
\resizebox{0.87\textwidth}{!}{%
\begin{tikzpicture}[x=1cm,y=0.9cm,
  core/.style={rectangle, rounded corners=1.5pt, draw=blue!65!black, fill=blue!10, minimum width=0.80cm, minimum height=0.46cm, align=center, font=\tiny, inner sep=1pt},
  state/.style={rectangle, rounded corners=1.5pt, draw=green!50!black, fill=green!10, minimum width=1.35cm, minimum height=0.48cm, align=center, font=\tiny, inner sep=1pt},
  output/.style={rectangle, rounded corners=1.5pt, draw=orange!70!black, fill=orange!14, minimum width=1.35cm, minimum height=0.48cm, align=center, font=\tiny, inner sep=1pt},
  flow/.style={-{Latex[length=1.4mm]}, thick, draw=gray!75},
  reuse/.style={-{Latex[length=1.4mm]}, thick, draw=green!50!black},
  repeat/.style={rectangle, rounded corners=2pt, draw=red!65!black, dashed, thick, inner sep=3pt}
]
\fill[green!50!black, opacity=0.05, rounded corners=3pt] (4.88,0.50) rectangle (11.80,4.00);
\node[font=\tiny\bfseries, text=green!45!black, anchor=south west] at (4.92,3.86) {compile};
\node[font=\scriptsize\bfseries, align=center] at (1.55,4.35) {(a) Fixed-output TT contractions};
\node[font=\tiny, text=red!65!black, align=center] at (1.55,3.95) {same leaf TT cores are scanned for each $S$};

\node[core] (gaone) at (0.55,3.44) {$G_a$};
\node[core] (gbone) at (1.52,3.44) {$G_b$};
\node[core] (gatwo) at (0.55,2.27) {$G_a$};
\node[core] (gbtwo) at (1.52,2.27) {$G_b$};
\node[core] (gathree) at (0.55,1.10) {$G_a$};
\node[core] (gbthree) at (1.52,1.10) {$G_b$};
\draw[flow] (gaone) -- (gbone);
\draw[flow] (gatwo) -- (gbtwo);
\draw[flow] (gathree) -- (gbthree);
\node[repeat, fit=(gaone)(gbthree)] {};

\node[output] (fone) at (3.65,3.44) {$I_\lambda^{(L)}(\{a\})$};
\node[output] (ftwo) at (3.65,2.27) {$I_\lambda^{(L)}(\{b\})$};
\node[output] (fthree) at (3.65,1.10) {$I_\lambda^{(L)}(\{a,b\})$};
\draw[flow] (gbone) -- node[above, font=\tiny] {$\lambda_\ell$} (fone);
\draw[flow] (gbtwo) -- node[above, font=\tiny] {$\lambda_\ell$} (ftwo);
\draw[flow] (gbthree) -- node[above, font=\tiny] {$\lambda_\ell$} (fthree);

\node[font=\scriptsize\bfseries, align=center] at (8.30,4.35) {(b) ReTRY: one shared path-polynomial scan};
\node[state] (pone) at (5.70,3.44) {$\mathbf H_{\{a\}}^{(L)}$};
\node[state] (ptwo) at (5.70,2.27) {$\mathbf H_{\{b\}}^{(L)}$};
\node[state] (pthree) at (5.70,1.10) {$\mathbf H_{\{a,b\}}^{(L)}$};
\node[font=\tiny, text=green!45!black] at (5.70,2.94) {Eq.~\ref{eq:compiled-state}};
\draw[flow, dashed] (pone) -- node[above, font=\tiny] {$\lambda_{\ell'}$} (fone);
\draw[flow, dashed] (ptwo) -- node[above, font=\tiny] {$\lambda_{\ell'}$} (ftwo);
\draw[flow, dashed] (pthree) -- node[above, font=\tiny] {$\lambda_{\ell'}$} (fthree);
\node[font=\tiny, text=gray!60!black, align=center] at (4.70,0.66) {delayed query (Eq.~\ref{eq:state-query})};

\node[state, minimum height=0.72cm] (qone) at (7.50,3.44) {$\mathbf Q_{L,\{a\}}$\\[1pt]\tiny$(0.50,\,0.50)$};
\node[state] (qtwo) at (7.50,2.27) {$\mathbf Q_{L,\{b\}}$};
\node[state] (qthree) at (7.50,1.10) {$\mathbf Q_{L,\{a,b\}}$};
\draw[reuse] (qone) -- (pone);
\draw[reuse] (qtwo) -- (ptwo);
\draw[reuse] (qthree) -- (pthree);
\node[font=\tiny, text=green!45!black, align=center] at (7.50,0.66) {synthetic division for each $S$ (Eq.~\ref{eq:synthetic-division})};

\coordinate (busmid) at (8.70,1.55);
\coordinate (busone) at (8.70,3.44);
\coordinate (bustwo) at (8.70,2.27);
\coordinate (busthree) at (8.70,1.10);
\draw[draw=green!50!black, thick] (busthree) -- (busone);
\draw[reuse] (busone) -- (qone.east);
\draw[reuse] (bustwo) -- (qtwo.east);
\draw[reuse] (busthree) -- (qthree.east);

\node[core] (ega) at (10.70,3.50) {$G_a$};
\node[core] (egb) at (10.70,2.65) {$G_b$};
\node[state, minimum height=0.72cm] (ee) at (10.70,1.55) {$\mathbf Q_{L,\emptyset}$\\[1pt]\tiny$(0.30,\,0.50,\,0.20)$};
\draw[reuse] (ega.south) -- (egb.north);
\draw[reuse, line width=1pt] (egb.south) -- (ee.north);
\draw[reuse] (ee.west) -- (busmid);
\node[font=\tiny, text=green!45!black, align=center] at (10.70,0.90) {path-polynomial recurrence};
\end{tikzpicture}%
}
\caption{Existing exact tree methods (left) apply the cardinality-weight table during traversal, fixing the interaction index and order in advance. ReTRY (right) postpones this contraction by compiling the reusable gap state $\mathbf H_S$, allowing different indices and orders to be queried later without another tree traversal.}
\label{fig:path-polynomial-reuse}\vspace{-1.0em}
\end{figure*}

As can be seen from Figure~\ref{fig:path-polynomial-reuse}, we want the cardinality-wise coefficients $Q$. To compute them efficiently, we introduce a path polynomial $p$. For a fixed output $S$, Eq.~\eqref{eq:cardinal-mobius-index} requires only the aggregated leaf contributions for each cardinality gap $u$, not the individual supersets. We encode the aggregate for each $u$ as the coefficient of $t^u$ in the following path polynomial:
\begin{equation}
\label{eq:leaf-polynomial}
\begin{aligned}
p_{L,S}&:=\prod_{k\in A_L(x)\setminus S}
\left(z_k^{(L)}+\Delta_k^{(L)}(x)t\right)\\[-2pt]
&=\sum_{u=0}^{|A_L(x)\setminus S|}Q_{L,S}[u]t^u.
\end{aligned}
\end{equation}
Expanding gives $p_{L,S}=Q_{L,S}[0]+Q_{L,S}[1]t+Q_{L,S}[2]t^2+\cdots$, where $Q_{L,S}[0]$ keeps every factor as $z$, $Q_{L,S}[1]$ picks $\Delta$ from exactly one feature, and $Q_{L,S}[2]$ picks $\Delta$ from exactly two features.
Figure~\ref{fig:path-polynomial-reuse}(b) continues the running example of Figure~\ref{fig:concept}.
There the path factors are \(z_a=0.6\), \(z_b=0.5\), \(\Delta_a=0.4\), and \(\Delta_b=0.5\).
Expanding the corresponding path polynomial therefore gives \((0.6+0.4t)(0.5+0.5t)=0.3+0.5t+0.2t^2\), so \(\mathbf{Q}{L,\emptyset}=(0.3,\,0.5,\,0.2)\).
If instead the output subset is fixed to \(S=\{a\}\), only the factor for \(b\) remains, \(0.5+0.5t\), and the reduced coefficient vector is \(\mathbf{Q}{L,\{a\}}=(0.5,\,0.5)\).
Let $B_{L,S}:=A_L(x)\setminus S$. Expanding the product in general yields

$$
Q_{L,S}[u]
=\sum_{\substack{R\subseteq B_{L,S}\\|R|=u}}
\prod_{k\in R}\Delta_k^{(L)}(x)
\prod_{k\in B_{L,S}\setminus R}z_k^{(L)}.
$$

Fix a compilation interaction order $\ell$, and let $\ell'\le\ell$ denote the interaction order of a later query. The coefficient vector contains the cardinality information required by any queried table $\lambda_{\ell'}(|S|,u)$. In particular, $B_{L,\emptyset}=A_L(x)$, so $\mathbf{Q}_{L,\emptyset}$ is the base vector before any output feature is fixed. A linear-time coefficient recurrence constructs $\mathbf{Q}_{L,\emptyset}$ in one scan of the active TT cores. For every requested $S\subseteq A_L(x)$, synthetic division gives the reduced polynomial without rescanning the cores or materializing a local M\"obius table of size $2^{|A_L(x)|}$:
\begin{equation}
\label{eq:synthetic-division}
p_{L,S}=\frac{p_{L,\emptyset}}{\prod_{k\in S}(z_k^{(L)}+\Delta_k^{(L)}(x)t)}.
\end{equation}
Figure~\ref{fig:path-polynomial-reuse} traces both steps for the leaf in Figure~\ref{fig:concept}: the path-polynomial scan yields $\mathbf{Q}_{L,\emptyset}$, and synthetic division derives each $\mathbf{Q}_{L,S}$ without rescanning the TT cores.

Instead of immediately applying the cardinality-weight table for a particular query, the compiler accumulates the leaf coefficients into a global, query-independent state. For each nonempty stored output $S$, its cardinality-gap coefficient vector is
\begin{equation}
\label{eq:compiled-state}
\begin{aligned}
H_S[u]
&:=\sum_{\substack{L\in\mathcal L\\S\subseteq A_L(x)}}
\kappa_L(x)\Bigl(\prod_{k\in S}\Delta_k^{(L)}(x)\Bigr)Q_{L,S}[u].
\end{aligned}
\end{equation}
By the definition of $Q_{L,S}$,
\begin{equation}
\label{eq:state-query}
H_S[u]=\sum_{\substack{U\supseteq S\\|U\setminus S|=u}}m(U),\;\;
I_S^{\lambda_{\ell'}}=\sum_{u=0}^{r_S}\lambda_{\ell'}(s,u)H_S[u].
\end{equation}
Figure~\ref{fig:path-polynomial-reuse} writes the per-leaf summand of Eq.~\eqref{eq:compiled-state} as $H_S^{(L)}[u]:=\kappa_L(x)\bigl(\prod_{k\in S}\Delta_k^{(L)}(x)\bigr)Q_{L,S}[u]$, so that $\mathbf H_S=\sum_L\mathbf H_S^{(L)}$, and its contracted leaf contribution as $I_\lambda^{(L)}(S):=\sum_u\lambda_{\ell'}(s,u)H_S^{(L)}[u]$.
As illustrated in Figure~\ref{fig:path-polynomial-reuse}(b), the compilation returns $H_S$.
 A query at interaction order $\ell'\le\ell$ applies only the corresponding terminal weights. Explicit cardinality-weight tables for FSI, SII, $k$-SII, BII, and STII are collected in the Appendix~\citep{tsai2023faithshap,grabisch1999axiomatic,banzhaf1965weighted,bordt2023gam,sundararajan2020shapley}.
We use the common empty-output convention $I_\emptyset=v(\emptyset)$, so the compiler stores only this baseline coordinate for $S=\emptyset$.

\begin{algorithm}[t]
\caption{Compile Once, Query Many}
\label{alg:retry}
\begin{algorithmic}[1]
\Require Tree ensemble, instance $x$, compilation order $\ell$
\Ensure Compiled states $\{\mathbf H_S\}_{S\subseteq A_L(x), |S|\le\ell}$

\State Set $H_{\emptyset}[0]\gets v(\emptyset)$
\State Set $\mathbf H_S\gets\mathbf 0$ for every nonempty
$S\subseteq A_L(x), |S|\le\ell$

\ForAll{leaves $L\in\mathcal L$}
    \State Compute $A_L(x)$ and $\kappa_L(x)$
    \State Construct $\mathbf Q_{L,\emptyset}$ by the path-polynomial recurrence
    \ForAll{$\emptyset\neq S\subseteq A_L(x)$ with $|S|\le \ell$}
        \State Obtain $\mathbf Q_{L,S}$ from $\mathbf Q_{L,\emptyset}$ by synthetic division
        \State $\displaystyle
        \mathbf H_S \mathrel{+}=
        \kappa_L(x)
        \left(\prod_{k\in S}\Delta_k^{(L)}(x)\right)
        \mathbf Q_{L,S}$
    \EndFor
\EndFor

\Statex
\Function{Query}{$S,\ell',\lambda_{\ell'}$}
    \If{$S=\emptyset$}
        \State \Return $v(\emptyset)$
    \Else
        \State \Return $\lambda_{\ell'}(|S|,\cdot)^\top\mathbf H_S$
    \EndIf
\EndFunction
\end{algorithmic}
\end{algorithm}

\begin{lemma}[Exact path-polynomial contraction]
\label{lem:path-polynomial-tt-state}
The path-polynomial recurrence computes $\mathbf Q_{L,\emptyset}$ exactly. For every $S\subseteq A_L(x)$, the synthetic division in Eq.~\eqref{eq:synthetic-division} returns $\mathbf Q_{L,S}$ exactly. The Appendix gives the proof.
\end{lemma}

\begin{theorem}[Compile--Query Exactness]
\label{thm:exactness}
Let \(v\) be the path-based value function of a tree ensemble at an instance
\(x\), and let \(\ell\) be the compilation interaction order.
For every query order \(\ell'\le\ell\), cardinality-weight table \(\lambda_{\ell'}\),
and output subset \(S\) with \(|S|\le\ell'\),
Algorithm~\ref{alg:retry} returns the value
\(\sum_{U\supseteq S}\lambda_{\ell'}\bigl(|S|,|U\setminus S|\bigr)m(U)\),
which equals \(I_S^{\lambda_{\ell'}}(v)\) and is exact in real arithmetic.
\end{theorem}

For a fixed nonempty path-supported output \(S\), define its gap width as 
\begin{equation} r_S := \max_{L:\,S\subseteq A_L(x)} \lvert A_L(x)\setminus S\rvert. \label{eq:gap-width} 
\end{equation} 
After omitting trailing coordinates that are identically zero, \(\mathbf H_S\in\mathbb{R}^{r_S+1}\). For a coefficient vector \(\lambda\in\mathbb{R}^{r_S+1}\), define the corresponding cardinality-based linear query by \[ q_{S,\lambda}(\mathbf H_S) := \lambda^\top\mathbf H_S. \] 
Write $\Lambda_S^{\mathrm{full}} := \mathbb{R}^{r_S+1}$ for the full admissible set of signed gap-coefficient vectors --- a modeling device rather than a finite panel of named indices; it identifies $\mathbf{H}_S$, since $\lambda = \mathbf{H}_S - \mathbf{H}'_S$ separates any two distinct states.

\begin{proposition}[Attainability and Minimality]
\label{prop:summary-dimension}
Fix \(S\neq\varnothing\), and suppose that \(S\subseteq A_L(x)\) for at least one leaf \(L\). Let $r_S$ be the gap width in Eq.~\eqref{eq:gap-width}.
Consider a single linear encoder \[ \mathbf y_S = E\mathbf H_S \in \mathbb{R}^{k_{\mathrm{enc}}}, \qquad E \in \mathbb{R}^{k_{\mathrm{enc}}\times(r_S+1)}, \] where \(E\) is fixed independently of the realized leaf coefficients and is used uniformly over the admissible class of finite signed sums of path-leaf games with gap width \(r_S\). Suppose that, for every \(\lambda\in\Lambda_S^{\mathrm{full}}\), there exists a decoder \[ \mathcal D_\lambda: \mathbb{R}^{k_{\mathrm{enc}}} \rightarrow \mathbb{R} \] such that \[ \mathcal D_\lambda(E\mathbf H_S) = q_{S,\lambda}(\mathbf H_S) = \lambda^\top\mathbf H_S \] for every admissible tree-ensemble game. Then \[ k_{\mathrm{enc}} \ge r_S+1. \] Consequently, \(\mathbf H_S\) has the minimum per-output dimension among uniform linear encodings that preserve every linear query induced by an arbitrary signed gap-coefficient vector. A minimum-dimensional representation, however, need not be unique. 
\end{proposition} 

The lower bound holds only for states that support every cardinal interaction index. If the set of query indices is fixed in advance, a strictly smaller state may suffice.

\subsection{Compilation and Query Cost}
\label{sec:compile-cost}
Tree-dependent path information can be precomputed once; only the observed-path factors and compiled coefficients depend on the explained instance.
Let $D_L$ be the number of split nodes on the path to leaf $L$, let $D=\max_LD_L$, and let $h=\max_L|\mathcal F_L|$ be the maximum number of features on a path. For a fixed output $S$, the local coefficient vector contains one entry for each feasible gap $u=0,\ldots,|A_L(x)\setminus S|$, and therefore has length at most $h+1$, rather than $2^h$ subset-resolved entries.
Compilation has two costs. First, traversing all leaf paths and constructing their active-path factors costs $\mathcal O(|\mathcal L|D)$. Second, for each leaf, ReTRY enumerates all active-path subsets $S$ with $1\le |S|\le\ell$, derives $\mathbf Q_{L,S}$, and accumulates the corresponding state. This costs $\mathcal O\!\left(
h\sum_{s=1}^{\ell}\binom hs
\right)
=\mathcal O(h^{\ell+1})$
per leaf for fixed $\ell$. Hence the total compilation cost is $\mathcal O\!\left(|\mathcal L|D+|\mathcal L|h^{\ell+1} \right).$
For fixed $\ell$, compilation is linear in the number of leaves and polynomial in the number of distinct features per path.
ReTRY stores $\mathbf H_S$ only for outputs
$S\in\mathcal P_\ell(x)$. Each stored output has one gap vector
$\mathbf H_S\in\mathbb R^{r_S+1}$. Therefore, the logical compiled-state size is
\[
N_{\mathrm{state}}(x)
=
1+
\sum_{S\subseteq A_L(x)\setminus\{\emptyset\}, |S|\le\ell}
(r_S+1),
\]
including one baseline coordinate for $S=\emptyset$.

After compilation, a single output requires the dot product $I_S^{\lambda_{\ell'}}=\sum_{u=0}^{r_S}\lambda_{\ell'}(s,u)H_S[u]$ and costs $\mathcal O(r_S)$. Applying one weight table to all stored outputs costs $\mathcal O(N_{\mathrm{state}}(x))$. Neither query cost depends on the number of tree nodes or leaves.

\begin{remark}[Worst-Case Tightness]
The $h^{\ell+1}$ dependence is tight for explicit compilation in the worst case: a path containing all $h$ features induces $1+\sum_{s=1}^{\ell}\binom{h}{s}(h-s+1)=\Theta(h^{\ell+1})$ stored coefficients through order $\ell$.
\end{remark}

\begin{proposition}[Active-Path Exactness]
\label{prop:active-path-exactness}
For any $S$ with $|S|\le\ell$, if $S\notin\mathcal P_{\ell}(x)$, then $\mathbf H_S=0$ and every later weight query for $S$ is zero. Such coefficient vectors need not be stored. In particular, if a feature $k$ is not used by the ensemble, then $I_{\{k\}}^{\lambda_{\ell'}}=0$. The Appendix gives the proof.
\end{proposition}
Moreover, because $h=\max_L|\mathcal F_L|$, we have $m(U)=0$ whenever $|U|>h$; hence, reconstruction through interaction order $h$ is exact. If two features never share a root-to-leaf path, their pair coefficient is zero for every queried cardinality-weight table, so the pair can be omitted from interaction audits.

\section{Experiments}
\label{sec:experiments}

\textbf{Setup.} 
We conducted experiments with XGBoost and LightGBM~\citep{chen2016xgboost,ke2017lightgbm}. 
We compare against two state-of-the-art methods, TreeSHAP-IQ and Quadrature-TreeSHAP~\citep{muschalik2024treeshapiq,wettenstein2026quadrature}.\footnote{Our comparisons use the official implementations released by the respective authors.} 
Since Quadrature-TreeSHAP supports only SII and only XGBoost, it repeats the same SII request $q$ times and appears solely in the XGBoost results. 

Three ablations isolate the value of reuse. 
Per-index is a no-reuse baseline that shows the cost of recomputing each requested index from scratch.
MIMO is a strong predeclared baseline that assumes all indices to be queried later are known in advance. 
Comparing against it therefore measures the cost of post hoc flexibility.
Full M\"obius follows the same compile--query design as ReTRY, but stores an uncompressed state.

We evaluate on six benchmark datasets: German Credit, Bank, Adult, Bike, COMPAS, and California~\citep{uci_ml_repo,kohavi1996scaling,fanaee2014event,angwin2016machine,pace1997sparse}.

\subsection{Compile Once, Query Many}
\label{sec:query-scaling}
\begin{figure}[t]
\centering
\includegraphics[width=\columnwidth]{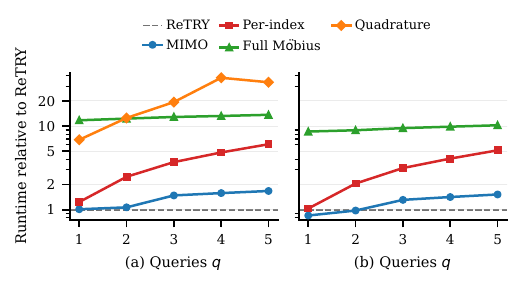}
\caption{Runtime relative to ReTRY on depth-6, 100-tree ensembles: (a) XGBoost at $\ell=2$ and (b) LightGBM at $\ell=3$. Ratios above one favor ReTRY. Each value is the median relative runtime across the six datasets.}
\label{fig:runtime-panels}
\end{figure}

Figure~\ref{fig:runtime-panels}(a) compares ReTRY with MIMO, per-index evaluation, the Full M\"obius table, and Quadrature-TreeSHAP on XGBoost at $\ell=2$ using 24 threads. We requested the ordered sequence SII, FSI, $k$-SII, BII, and STII, using the first $q$ indices of this sequence.
Per-query cost of the Full M\"obius table is as low as ReTRY's and both curves stay nearly flat; the consistent margin of more than $10\times$ therefore comes entirely from compilation, where the uncontracted table is far larger. 
MIMO, despite declaring all indices in advance, is only on par with ReTRY at $q=1$ and $q=2$, and ReTRY leads from $q=3$ onward. Against Quadrature-TreeSHAP, the margin exceeds $6\times$ already at $q=1$, before any reuse benefit applies.
Figure~\ref{fig:runtime-panels}(b) reports the LightGBM results at $\ell=3$ using 24 threads. At $q=1$, MIMO has $13.0\%$ lower latency than ReTRY.
That ReTRY overtakes MIMO from $q=3$ --- without ever fixing its queries in advance --- is the practically important observation, and it follows directly from the near-zero query cost.

Relative to TreeSHAP-IQ, ReTRY is approximately \(3{,}034\times\) faster for a single query and \(6{,}113\times\) faster for two sequential queries, based on the cluster-balanced geometric mean.

Table~\ref{tab:single-thread-runtime} tests total runtime as $q$ grows at 100 trees. At $q=1$, ReTRY trails MIMO by $7\%$ and per-index evaluation by $5\%$. As $q$ increases, ReTRY's cumulative runtime stays nearly constant, whereas every baseline grows with each additional query, so ReTRY is ahead of all four baselines at $q=2$ and $2.1$ to $5.0\times$ faster at $q=5$. In practice, the first query costs a few percent more, and every subsequent query returns faster.

\begin{table}[t]
\centering
\small
\begin{tabular}{lrrr}
\toprule
Method & $q=1$ & $q=2$ & $q=5$ \\
\midrule
ReTRY & 0.443 (1.00) & \textbf{0.444} (1.00) & \textbf{0.444} (1.00) \\
MIMO & \textbf{0.413} (0.93) & 0.524 (1.18) & 0.949 (2.14) \\
Per-index & 0.420 (0.95) & 0.881 (1.98) & 2.204 (4.96) \\
Full M\"{o}bius & 1.188 (2.68) & 1.287 (2.90) & 1.541 (3.47) \\
Quadrature & 0.372 (0.84) & 0.741 (1.67) & 1.843 (4.15) \\
\bottomrule
\end{tabular}

\caption{Cumulative runtime (ms) per query on one thread, for 100-tree XGBoost at $\ell=2$, with ratios relative to ReTRY ($\times$). Each value is the cluster-balanced geometric mean over the six datasets.}
\label{tab:single-thread-runtime}
\end{table}

\begin{table}[!t]
\centering
\footnotesize
\setlength{\tabcolsep}{2pt}
\begin{tabular}{lrrr}
\toprule
Method & $q=1$ & $q=2$ & $q=5$ \\
\midrule
ReTRY & \textbf{126.9} (1.00) & \textbf{127.4} (1.00) & \textbf{128.7} (1.00) \\
MIMO & 129.9 (1.02) & 140.5 (1.10) & 211.6 (1.64) \\
Per-index & 153.5 (1.21) & 306.4 (2.40) & 744.3 (5.79) \\
Full M\"{o}bius & 1221.2 (9.63) & 1267.0 (9.94) & 1408.4 (10.95) \\
Quadrature & 2984.8 (23.53) & 5503.1 (43.18) & 12713.3 (98.81) \\
\bottomrule
\end{tabular}

\caption{Cumulative runtime (ms) for a 1000-instance global explanation, depth-6, 100-tree XGBoost at $\ell=2$, with ratios relative to ReTRY ($\times$). Each is the cluster-balanced geometric mean over five datasets and three seeds.}
\label{tab:global-cohort-runtime}
\vspace{0.6em}
\begin{tikzpicture}[x=0.0150cm,y=0.62cm,font=\small]
\draw[->,thin] (0,-0.55) -- (204.8,-0.55) node[right] {KiB};
\foreach \x in {0,40,80,120,160,200} {
  \draw[black!35] (\x,-0.61) -- (\x,-0.49);
  \node[anchor=north] at (\x,-0.64) {\x};
}
\node[anchor=east] at (-5,1) {ReTRY};
\fill[blue!65] (0,0.83) rectangle (22.0,1.17);
\node[anchor=west] at (26.8,1) {22.0};
\node[anchor=east] at (-5,0) {Full M\"{o}bius};
\fill[black!45] (0,-0.17) rectangle (155.4,0.17);
\node[anchor=west] at (160.2,0) {155.4};
\end{tikzpicture}
\captionof{figure}{Compiled state memory for a 1000-instance global explanation (depth-12, 100-tree Adult LightGBM, $\ell=3$). Bars show median per-record state over three seeds for the two compile--query methods.}
\label{fig:global-cohort-memory}
\end{table}

\begin{figure*}[!t]
\centering
\begin{minipage}[t]{0.285\textwidth}
\centering
\includegraphics[width=\textwidth]{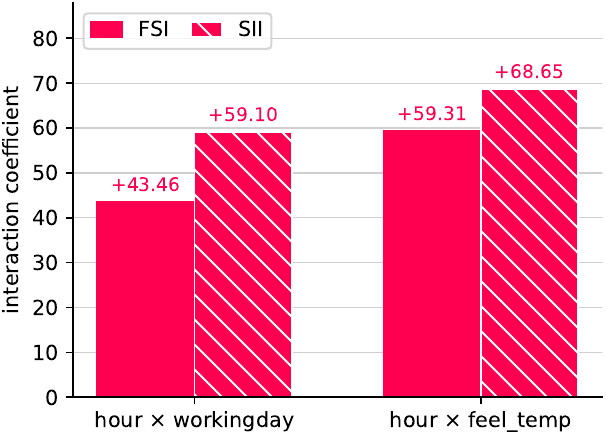}\\[-2pt]
{\small (a)}
\end{minipage}\hspace{0.006\textwidth}%
\begin{minipage}[t]{0.285\textwidth}
\centering
\includegraphics[width=\textwidth]{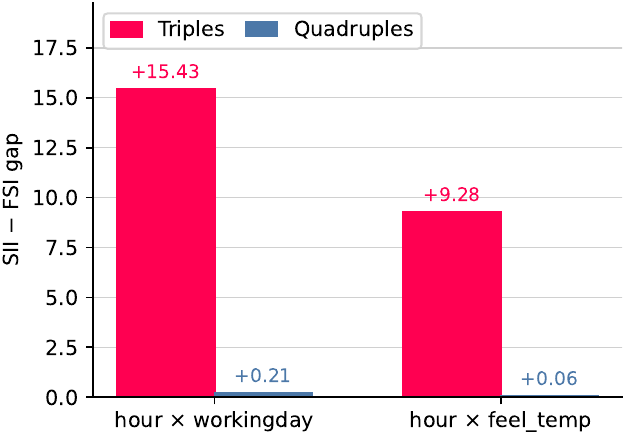}\\[-2pt]
{\small (b)}
\end{minipage}\hspace{0.006\textwidth}%
\begin{minipage}[t]{0.418\textwidth}
\centering
\includegraphics[width=\textwidth]{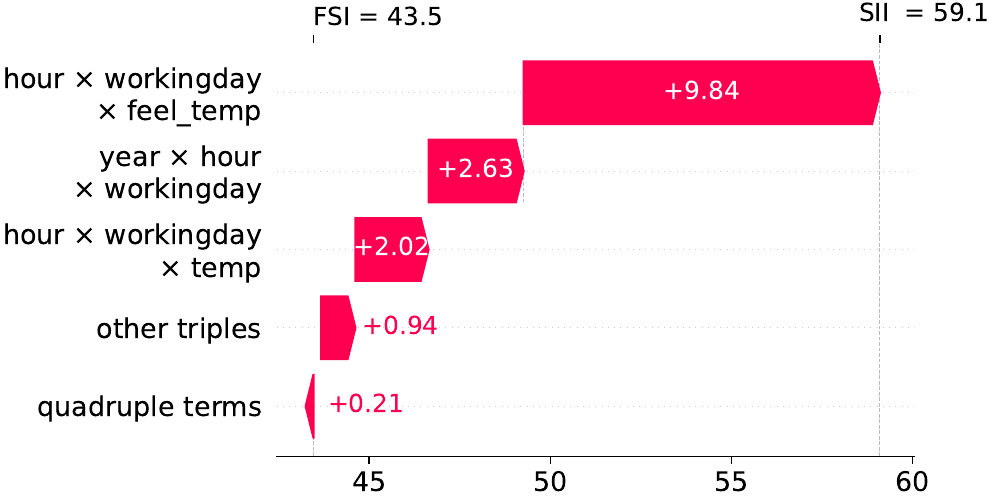}\\[-2pt]
{\small (c)}
\end{minipage}
\caption{Post-hoc audit of the SII--FSI disagreement on the Bike dataset. (a) Pairwise SII and FSI values for hour$\times$workingday and hour$\times$feel\_temp. (b) Source-order decomposition of each SII--FSI difference. (c) Signed M\"obius-source contributions to the hour$\times$workingday difference, ordered by magnitude. All panels are evaluated from the same compiled state.}
\label{fig:casestudy}
\end{figure*}

\subsection{Global Explanation Throughput}
\label{sec:global-throughput}
Table~\ref{tab:global-cohort-runtime} shows how per-instance margins that look modest in Table~\ref{tab:single-thread-runtime} become decisive at scale: MIMO is within $2\%$ of ReTRY at $q=1$ but $1.64\times$ slower by $q=5$, and Quadrature-TreeSHAP grows from $23.53\times$ to $98.81\times$. ReTRY's own total is nearly flat --- moving from one to five global explanations adds $1.8$\,ms, about $0.45$\,ms per additional index over all $1000$ instances --- because once each instance is compiled, every further index is a weight contraction on the stored states. Global analyses, where several indices are compared over the same cohort, are thus exactly the regime in which the compile--query separation pays the most.

Figure~\ref{fig:global-cohort-memory} isolates the two compile-once methods that retain a reusable state on a deeper model (depth-12 Adult LightGBM, $\ell=3$) and answers the remaining question: whether that state is small enough to keep. ReTRY's per-record state is fixed at $22.0$\,KiB, whereas the Full M\"obius table reaches $155.4$\,KiB --- about $7\times$ larger, while ReTRY stores one $(r_S+1)$-dimensional spectrum per output.

\subsection{What a Post-Hoc Query Changes}\label{sec:semantic-diff}
We ask whether ReTRY's compiled state can reveal why two interaction indices disagree without revisiting the trees. On the Bike dataset, we first queried pairwise SII for a fixed record and then switched to FSI after inspecting the initial results. We selected two domain-relevant pairs, hour$\times$workingday and hour$\times$feel\_temp, whose SII and FSI values differed substantially.

We next decomposed each SII--FSI difference by the source order of the contributing M\"obius coefficients. Triple terms account for $98.6\%$ and $99.3\%$ of the absolute disagreement mass for the two pairs, respectively, while quadruple terms contribute little. For hour$\times$workingday, the dominant source is the triple hour$\times$workingday$\times$feel\_temp: its M\"obius coefficient is $19.68$, and the corresponding weight difference of $1/2$ contributes $+9.84$ to the pair-level gap.

This sequence illustrates the intended compile--query workflow. The initial pair explanation, the alternative-index query, the source-order decomposition, and the individual source inspection are all evaluated from the same compiled state. Each follow-up is chosen after observing the previous result and requires neither a new tree traversal nor recompilation.

\section{Discussion and Conclusion}
\label{sec:discussion}

\paragraph{Discussion and Limitations.}
We have formalized the Compile--Query problem, and there is no existing research that addresses it. 
Therefore, we adopt na\"ive baselines from the multi-explanation problem, which is a superset of Compile--Query.
While MIMO covers the aforementioned problem by processing multiple indices at once, it does not directly address the Compile--Query problem.
Despite MIMO's advance knowledge of the query set, it is noteworthy that ReTRY outperforms MIMO in speed starting from q=3.
Full M\"obius has a larger compiled state and slower first compile than ReTRY, lacking a minimality guarantee.
This confirms that the bottleneck in the Compile--Query problem lies in the compile phase, not the query itself. 
The single-thread experiment shows that ReTRY's competitive first-query speed relied on leaf-wise parallelism, which is enabled by linearity.
If multiple threads were not used, constructing a single large TT would be faster than computing each leaf, which could lead to TT-rank amplification or loss of exactness due to TT-truncation.

Proposition~\ref{prop:summary-dimension} gives minimality only when the compiled state must answer every CII.
If the indices and orders are fixed in advance, a smaller state can suffice by retaining only what those weight tables need.
The same holds for the terminal TT bond.
When every CII must be supported, each gap coefficient is needed, so the bond cannot be truncated without losing exactness.
If only some CIIs are required, however, the bond may be reduced or approximated.
Our study assumes queries over CIIs.
Future work should not merely prune the supported index set, but determine which indices aid model understanding and auditing.
Once that is clear, the appropriate coverage and size of the compiled state follow naturally.

\par\medskip
\paragraph{Conclusion.}
We proposed ReTRY to eliminate redundant computation across later explanations. Through theory and experiments, we showed that ReTRY remains competitive in runtime on the first query, attains a minimal compiled state, and is therefore worth adopting whether or not later queries arise. Our study assumes that users query only cardinal interaction indices. Rather than merely enlarging or shrinking the supported index set, future work should identify which interaction indices matter in practice.

\bibliography{aaai2027,supplementary_corrections}

\clearpage
\appendix
\setcounter{secnumdepth}{3}

\section{Path-Based Tree Games and Leaf M\"obius Factorization}
\label{app:path-factorization}

\subsection{Notation and assumptions}

Let $\N=\{1,\ldots,d\}$ be the feature set, $x$ the instance being
explained, and $v:2^\N\rightarrow\mathbb R$ the path-based value function.
As in the main text, TT abbreviates tensor train.
For a leaf $L$, let $\mathrm{path}(L)$ be its root-to-leaf sequence of split
nodes, $\mathcal F_L$ the distinct features appearing on that path, and
$\mathrm{val}(L)$ its prediction value.  At a node $n$ on the path to $L$,
the path-based rule contributes
\[
\omega_{n,L}(b;x)=
\begin{cases}
\one\{x\text{ follows the branch toward }L\}, & b=1,\\
c_{\mathrm{child}(n,L)}/c_n, & b=0,
\end{cases}
\]
where $b$ indicates whether the split feature is observed and $c_n>0$ is the
training cover stored at node $n$.  The analysis assumes axis-aligned binary
splits and positive cover on every retained path.  These are precisely the
conditions used by the XGBoost and LightGBM path-based explainers in our
experiments.

A feature may be split more than once on the same path.  We therefore group
all node factors belonging to feature $k$:
\begin{align*}
o_k^{(L)}(x)
&=\prod_{\substack{n\in\mathrm{path}(L)\\f(n)=k}}
\omega_{n,L}(1;x),\\
z_k^{(L)}
&=\prod_{\substack{n\in\mathrm{path}(L)\\f(n)=k}}
\omega_{n,L}(0;x).
\end{align*}
We write $\Delta_k^{(L)}(x)=o_k^{(L)}(x)-z_k^{(L)}$.
For $k\notin\mathcal F_L$, both factors are one and hence
$\Delta_k^{(L)}(x)=0$.  The active-path feature set is
\[
A_L(x)=\{k\in\mathcal F_L:\Delta_k^{(L)}(x)\neq0\}.
\]
\subsection{Repeated splits and affine factorization}

\paragraph{Lemma A.1 (feature-wise grouping).}
For every coalition $T\subseteq\N$, the contribution of leaf $L$ is
\begin{equation}
v_L(T)
=\mathrm{val}(L)
\prod_{k\in\mathcal F_L}
\left(z_k^{(L)}+\Delta_k^{(L)}(x)\one\{k\in T\}\right).
\label{eq:supp-leaf-game}
\end{equation}
This identity remains valid when a feature occurs at multiple nodes on the
path.

\paragraph{Proof.}
Under the path-based rule, the probability of reaching $L$ is the
product of its node factors.  Each node factor depends only on the observation
bit of the feature split at that node.  Commutativity therefore permits the
product to be regrouped by feature, including all repeated occurrences of
that feature.  The grouped factor takes value $z_k^{(L)}$ when $k\notin T$
and $o_k^{(L)}(x)$ when $k\in T$.  The unique affine function on this binary
input is $z_k^{(L)}+\Delta_k^{(L)}(x)\one\{k\in T\}$, which proves
Eq.~\eqref{eq:supp-leaf-game}. \hfill$\square$

\paragraph{Lemma A.2 (leaf M\"obius coefficients).}
Let $m_L$ be the M\"obius transform of $v_L$.  Then
\begin{equation}
\begin{aligned}
m_L(U)={}&
\mathrm{val}(L)
\prod_{k\in U}\Delta_k^{(L)}(x)
\prod_{k\in\mathcal F_L\setminus U}z_k^{(L)}\\[-2pt]
&{}\times
\prod_{k\notin\mathcal F_L}\one\{k\notin U\}.
\end{aligned}
\label{eq:supp-leaf-mobius}
\end{equation}
Consequently, $m_L(U)=0$ unless $U\subseteq A_L(x)$ after the
coalition-independent inactive factors have been absorbed into
\[
\kappa_L(x)=\mathrm{val}(L)
\prod_{k\in\mathcal F_L\setminus A_L(x)}z_k^{(L)}.
\]

\paragraph{Proof.}
The M\"obius coefficient is
$m_L(U)=\sum_{T\subseteq U}(-1)^{|U|-|T|}v_L(T)$.
Substituting Eq.~\eqref{eq:supp-leaf-game} makes this alternating sum
separable across features.  For $k\in U$, the two terms give
$o_k^{(L)}(x)-z_k^{(L)}=\Delta_k^{(L)}(x)$; for $k\notin U$, the remaining term is
$z_k^{(L)}$.  A feature outside the path has difference zero, producing the
last indicator in Eq.~\eqref{eq:supp-leaf-mobius}.  If a path feature is
inactive, selecting it likewise introduces a zero factor. \hfill$\square$

Summing leaves gives $m(U)=\sum_Lm_L(U)$.  Eq.~\eqref{eq:supp-leaf-mobius}
is the rank-one leaf tensor used in the main text and establishes that no
dense $2^d$ value or M\"obius tensor is required.

\begin{table}[!t]
\centering
\setlength{\tabcolsep}{3pt}
\renewcommand{\arraystretch}{1.16}
\begin{tabular}{@{}>{\bfseries\raggedright\arraybackslash}p{0.13\columnwidth}
                    >{\raggedright\arraybackslash}p{0.79\columnwidth}@{}}
\toprule
Index & \multicolumn{1}{l}{Weight $\lambda_\ell(s,u)$}\\
\midrule
FSI &
\(\displaystyle
\begin{cases}
1, & u=0,\\
0, & 1\le u\le \ell-s,\\
\begin{aligned}
&(-1)^{\ell-s}\frac{s}{\ell+s}\binom{\ell}{s}\\[-1pt]
&\quad{}\times
\frac{\binom{s+u-1}{\ell}}
     {\binom{s+u+\ell-1}{\ell+s}}
\end{aligned}
& u>\ell-s.
\end{cases}\)\\
\addlinespace[3pt]
SII & \(\displaystyle \frac{1}{u+1}\)\\
\addlinespace[3pt]
$k$-SII &
\(\displaystyle
\begin{aligned}
&\sum_{j=0}^{\min(u,\ell-s)}
\binom{u}{j}\frac{B_j}{u-j+1},\\[-1pt]
&B_0=1,\\[-1pt]
&B_j=-\frac{1}{j+1}
\sum_{r=0}^{j-1}\binom{j+1}{r}B_r.
\end{aligned}\)\\
\addlinespace[3pt]
BII & \(\displaystyle 2^{-u}\)\\
\addlinespace[3pt]
STII &
\(\displaystyle
\begin{cases}
\one\{u=0\}, & s<\ell,\\
\binom{s+u}{s}^{-1}, & s=\ell.
\end{cases}\)\\
\bottomrule
\end{tabular}
\caption{Closed-form cardinality weights for the five indices used in the paper.
$B_j$ denotes the Bernoulli numbers under the $B_1=-1/2$ convention.}
\label{tab:lambda-tables}
\end{table}
\section{Cardinality-Weight Tables}
\label{app:weight-tables}

\subsection{Closed forms}

A cardinal interaction index (CII) assigns an interaction value to each output
$S$ using coefficients that depend on a M\"obius superset $U\supseteq S$ only
through the cardinalities of $S$ and $U\setminus S$.

For a requested interaction order $\ell$, output $S$ of size $s$, and
M\"obius source gap $u=|U\setminus S|$, every supported index has the form
\[
I_S^{\lambda_\ell}(v)=\sum_{U\supseteq S}\lambda_\ell(s,u)m(U).
\]
Table~\ref{tab:lambda-tables} lists the exact cardinality-weight table used by
ReTRY.  The table applies to $1\le s\le\ell$ and $u\ge0$.  We use the common
empty-output convention $\lambda_\ell(0,0)=1$ and
$\lambda_\ell(0,u)=0$ for $u>0$, so the empty output stores the baseline
$v(\emptyset)$.

The FSI row is the M\"obius-domain form of the Faithful Shapley Interaction
Index~\citep{tsai2023faithshap_supp}.  The remaining rows correspond to the
Shapley Interaction Index~\citep{grabisch1999axiomatic}, the $k$-Shapley
Interaction Index, introduced as $n$-Shapley Values by
\citet{bordt2023gam}, the Banzhaf Interaction
Index~\citep{grabisch1999axiomatic,banzhaf1965weighted}, and the
Shapley--Taylor Interaction Index~\citep{sundararajan2020shapley}.

\subsection{Why the named indices are CIIs}

For $T\subseteq\N\setminus S$, define the discrete derivative
\[
\Delta_Sv(T)=\sum_{R\subseteq S}(-1)^{s-|R|}v(T\cup R).
\]
M\"obius inversion gives the useful identity
\begin{equation}
\Delta_Sv(T)=\sum_{R\subseteq T}m(S\cup R).
\label{eq:supp-derivative-mobius}
\end{equation}
Thus, whenever an interaction index averages $\Delta_Sv(T)$ with a coefficient
that depends only on $|T|$, exchanging the two finite sums yields a coefficient
for $m(S\cup R)$ that depends only on $|R|$.  This is exactly the CII form.

\paragraph{SII.}
With $n=d-s$,
\[
I_S^{\SII}
=\sum_{T\subseteq\N\setminus S}
\frac{|T|!(n-|T|)!}{(n+1)!}\Delta_Sv(T).
\]
For a fixed $R$ of size $u$, Eq.~\eqref{eq:supp-derivative-mobius}
includes $m(S\cup R)$ whenever $T\supseteq R$.  Therefore its coefficient is
\[
\sum_{t=u}^{n}\binom{n-u}{t-u}
\frac{t!(n-t)!}{(n+1)!}
=\frac{1}{u+1},
\]
where the final equality follows by cancelling factorials and applying the
hockey-stick identity.

\paragraph{BII.}
The Banzhaf Interaction Index (BII) uniformly averages derivatives:
$I_S^{\BII}=2^{-n}\sum_{T\subseteq\N\setminus S}\Delta_Sv(T)$.
A fixed $R$ of size $u$ occurs in $2^{n-u}$ derivative terms, so its
coefficient is $2^{-u}$.

\paragraph{STII.}
For $s<\ell$, STII assigns the lower-order discrete derivative at the empty
context, which retains only $m(S)$.  At the boundary $s=\ell$, the
random-order definition assigns a unanimity component $m(U)$ equally among
its $\binom{|U|}{\ell}$ size-$\ell$ subsets.  Hence its coefficient for
$U\supseteq S$ is $\binom{s+u}{s}^{-1}$.

\paragraph{$k$-SII.}
The $k$-SII construction satisfies
\[
I_S^{\KSII}
=\sum_{\substack{R\supseteq S\\|R|\le\ell}}
B_{|R|-s}I_R^{\SII}.
\]
Fix $U\supseteq S$ with gap $u$.  For an intermediate $R$, choose
$j=|R\setminus S|$ of the $u$ added features, and use the SII coefficient
$1/(u-j+1)$ of $m(U)$ in $I_R^{\SII}$.  Summing over the
$\binom uj$ choices gives the row in Table~\ref{tab:lambda-tables}.
Unlike SII and BII, $k$-SII is efficient by definition: summing $I_S^{\KSII}$
over every $S$ with $|S|\le\ell$, including the empty output, must reproduce
the model prediction exactly.

\paragraph{FSI.}
FSI is not defined by averaging discrete derivatives, so the exchange above
does not apply to it directly.  It is instead the solution of a weighted
least-squares reconstruction problem, and Theorem~19 of
\citet{tsai2023faithshap_supp} states that solution in the M\"obius basis: the
coefficient attached to a source $U\supseteq S$ depends on $|U|$ and $|S|$
only.  Writing $t=|U|=s+u$ in that statement gives
\[
(-1)^{\ell-s}\frac{s}{\ell+s}\binom{\ell}{s}
\frac{\binom{s+u-1}{\ell}}
{\binom{s+u+\ell-1}{\ell+s}}
\quad\text{for } u>\ell-s,
\]
with coefficient $1$ at $u=0$ and $0$ for $1\le u\le\ell-s$, since a strict
superset of order at most $\ell$ is already carried by its own coefficient.
This is the FSI row of Table~\ref{tab:lambda-tables}, so FSI is a CII and is
answered by the same terminal contraction as the other four indices.

\section{Proof of Proposition 1: Attainability and Minimality}
\label{app:prop1}

Fix a nonempty output $S$ and write $r=r_S$.  We first show that the
admissible class in Proposition~1 spans every vector in
$\mathbb R^{r+1}$.

Choose $r+1$ distinct rational numbers $c_i\in(0,1)$, $i=0,\ldots,r$, and let
$a_i=(1-c_i)/c_i$.  For each $i$, construct one path-leaf game whose active
set is $S\cup R$, where $R\cap S=\emptyset$ and $|R|=r$.  Let every feature in
$R$ have path factors $z_k=c_i$ and $\Delta_k=1-c_i$.  These factors are
realized by an explicit chain tree.  Write $c_i=p_i/q_i$ with
$0<p_i<q_i$.  At each split for a feature in $R$, let the distinguished
on-path child have cover fraction $p_i/q_i$ and let $x$ follow that child.
Thus $z_k=p_i/q_i=c_i$, $o_k(x)=1$, and $\Delta_k=1-c_i$.  Assign every
feature in $S$ the fixed factors $z_k=1/2$, $o_k(x)=1$, and $\Delta_k=1/2$.
Starting with a root cover equal to a common multiple of all denominators,
propagate the prescribed on-path cover and assign the positive remainder to
the sibling; multiplying the root cover by the product of the denominators
makes every cover a positive integer.  Give all off-path sibling leaves value
zero, and choose the signed value of the distinguished leaf so that the common
factor contributed by $S$ and $\kappa_L$ scales to one.  Hence each required
factorization is realized by a finite tree with valid positive integer covers,
while the leaf value supplies arbitrary signed scaling.

For this game, the gap vector for $S$ is
\begin{align}
H_S^{(i)}[u]
&=\binom{r}{u}c_i^{\,r-u}(1-c_i)^u\notag\\
&=c_i^r\binom{r}{u}a_i^u,\qquad u=0,\ldots,r.
\label{eq:supp-vandermonde-row}
\end{align}
Let $V$ be the matrix whose $i$th row is
$(H_S^{(i)}[0],\ldots,H_S^{(i)}[r])$.  Eq.~\eqref{eq:supp-vandermonde-row} gives
\[
V=D_cV_aD_b,\qquad
D_c=\operatorname{diag}(c_0^r,\ldots,c_r^r),
\]
\[
V_a=
\begin{bmatrix}
1&a_0&\cdots&a_0^r\\
\vdots&\vdots&&\vdots\\
1&a_r&\cdots&a_r^r
\end{bmatrix},
\qquad
\]
\[
D_b=\operatorname{diag}\!\left(\binom r0,\ldots,\binom rr\right).
\]
Both diagonal matrices are invertible, and $V_a$ is a
Vandermonde matrix with distinct nodes $a_i$.  Thus $V$ is invertible and the
$r+1$ attainable vectors form a basis.

The admissible class consists of finite signed sums of path-leaf games.
Adding two such ensembles concatenates their leaves, and multiplying a game
by a scalar multiplies its leaf values.  Hence the class is closed under
finite linear combinations.  Since it contains the basis above, every vector
in $\mathbb R^{r+1}$ is attainable.

Now let $E\in\mathbb R^{k_{\mathrm{enc}}\times(r+1)}$ be a uniform linear encoder.
If $k_{\mathrm{enc}}<r+1$, then $\ker E$ contains a nonzero vector $\mathbf z$.
Both $\mathbf z$ and $\mathbf 0$ are attainable and have the same encoded
state.  However, the allowed query vector $\lambda=\mathbf z$ gives
\[
q_{S,\mathbf z}(\mathbf z)-q_{S,\mathbf z}(\mathbf 0)
=\mathbf z^\top\mathbf z>0,
\]
which no decoder receiving the identical encoded state can reproduce.  This
contradiction proves $k_{\mathrm{enc}}\ge r+1$.

The bound is per output $S$ and is stated for the encoder class that every
compared method uses: one linear map applied uniformly, with the query vector
unknown at compile time.  Within that class it is tight, since the admissible
family spans $\mathbb R^{r+1}$.  Outside it the argument claims nothing:
nonlinear encoders, a joint encoder shared across outputs, and post-hoc
compression of one realized state are not covered.  The predeclared case shows
why the distinction matters: for fixed rows
$\Lambda\in\mathbb R^{q\times(r+1)}$, any basis of the row space needs only
$\rank(\Lambda)$ coordinates, but such a state cannot answer a later row
outside that span.

\section{Proofs of the Compile--Query Results}
\label{app:proofs}

\subsection{Proof of Lemma 1: path-polynomial TT state}

Enumerate the active-path features $A_L(x)=\{k_1,\ldots,k_{h_L}\}$, where
$h_L=|A_L(x)|\le h$.  After
processing the first $j$ factors, write
\[
p^{(j)}(t)=\prod_{i=1}^{j}(z_{k_i}^{(L)}+\Delta_{k_i}^{(L)}(x)t)
=\sum_{u=0}^{j}q^{(j)}[u]t^u.
\]
The initialization is $q^{(0)}[0]=1$.  Multiplication by the next factor gives
\begin{equation}
q^{(j+1)}[u]
=z_{k_{j+1}}^{(L)}q^{(j)}[u]
+\Delta_{k_{j+1}}^{(L)}(x)q^{(j)}[u-1],
\label{eq:supp-poly-recurrence}
\end{equation}
with out-of-range entries set to zero.  Induction on $j$ proves that the
recurrence returns every coefficient of $p_{L,\emptyset}$ exactly.

For one divisor $z+\Delta t$, let $a(t)=\sum_{u=0}^{n}a_ut^u$ be a polynomial
of degree $n$ and let $b(t)=\sum_{u=0}^{n-1}b_ut^u$ satisfy
$a(t)=(z+\Delta t)b(t)$.  In exact arithmetic, if $z\neq0$, forward synthetic
division uses
\[
b_0=a_0/z,\qquad b_u=(a_u-\Delta b_{u-1})/z.
\]
If $z=0$, activity guarantees $\Delta\neq0$, and backward division uses
\[
b_{n-1}=a_n/\Delta,\qquad
b_{u-1}=(a_u-zb_u)/\Delta.
\]
Because every requested factor is known to divide
$p_{L,\emptyset}$, either recurrence returns the exact quotient in real
arithmetic.  Repeating it for $k\in S$ returns
$p_{L,S}=p_{L,\emptyset}/\prod_{k\in S}(z_k+\Delta_kt)$.

The float32 implementation does not choose the forward recurrence merely
because $z\neq0$.  For each factor, it first extracts
$c=\max\{|z|,|\Delta|\}$ into the leaf scale and divides the normalized
factor $(z/c)+(\Delta/c)t$ in the direction of its unit-magnitude
coefficient: forward when $|z|\geq|\Delta|$ and backward otherwise.
Consequently, neither recurrence divides by the smaller coefficient; the
$z=0$ case is handled by the same backward rule rather than by a separate
floating-point equality test.

Finally, fix output bits $S$ in the rank-one leaf tensor.  A selected output
feature contributes its $\Delta_k$ branch.  Every remaining active core
contributes either $z_k$ without increasing the source-gap count or
$\Delta_k$ while increasing it by one.  Leaving that count bond open applies
exactly recurrence~\eqref{eq:supp-poly-recurrence}.  Its open-bond entries are
therefore $\mathbf Q_{L,S}$, proving the TT-contraction equivalence.

\subsection{Proof of Theorem 1: compile--query exactness}

Assume every queried table uses the stated empty-output convention
$\lambda_{\ell'}(0,0)=1$ and $\lambda_{\ell'}(0,u)=0$ for $u>0$.
By Lemma~A.2, the contribution of leaf $L$ to a superset
$U=S\cup R$, where $R\subseteq A_L(x)\setminus S$, is
\begin{align*}
m_L(S\cup R)
={}&\kappa_L(x)
\left(\prod_{k\in S}\Delta_k^{(L)}(x)\right)
\left(\prod_{k\in R}\Delta_k^{(L)}(x)\right)\\[-2pt]
&{}\times
\left(\prod_{k\in A_L(x)\setminus(S\cup R)}z_k^{(L)}\right).
\end{align*}
Summing all $R$ of size $u$ produces the coefficient
$Q_{L,S}[u]$ of the path polynomial.  Summing leaves then gives
\begin{align*}
H_S[u]
&=\sum_{L:S\subseteq A_L(x)}
\kappa_L(x)\left(\prod_{k\in S}\Delta_k^{(L)}(x)\right)Q_{L,S}[u]\\
&=\sum_{\substack{U\supseteq S\\|U\setminus S|=u}}
\sum_Lm_L(U)
=\sum_{\substack{U\supseteq S\\|U\setminus S|=u}}m(U).
\end{align*}
Contracting this identity with a requested cardinality-weight row yields
\[
\sum_u\lambda_{\ell'}(|S|,u)H_S[u]
=\sum_{U\supseteq S}
\lambda_{\ell'}(|S|,|U\setminus S|)m(U),
\]
which is the defining CII query for every nonempty supported $S$.  If
$|S|\le\ell$ but no active leaf path for $x$ contains $S$, Proposition~2
shows that the query is zero and no coefficient vector need be stored.  The
empty output is returned directly as $v(\emptyset)$.  Thus any later
$\ell'\le\ell$ is covered.

\subsection{Proof of Proposition 2: active-path exactness}

Let $1\le |S|\le\ell$ and suppose no active leaf path for $x$ contains $S$.
For every $U\supseteq S$ and every leaf $L$,
Eq.~\eqref{eq:supp-leaf-mobius} then contains at least one selected feature
outside $A_L(x)$ and is zero.  Hence $m(U)=0$ for every such $U$, all
coordinates of $\mathbf H_S$ vanish, and every cardinality-weight query
returns zero.

An unused feature belongs to no $\mathcal F_L$ and is therefore a special
case.  Moreover, $|A_L(x)|\le h$ for every leaf, so no leaf can support
$U$ with $|U|>h$; summing leaves gives $m(U)=0$.  If two features never
co-occur on a root-to-leaf path, no active path contains their pair, so all
pair queries are zero by the same argument.

\section{Experimental and Reproducibility Details}
\label{app:experiments}

Unless otherwise stated, runtime ratios are computed from paired observations
and summarized as cluster-balanced geometric means over
$(\text{dataset},\text{seed})$ clusters.

The reported runs used an Intel Core Ultra 9 285K CPU (24 physical cores),
64\,GB RAM, and Ubuntu 24.04.3 LTS.  No GPU was used.  The environment used
Python 3.12.3, NumPy 2.4.6, SciPy 1.18.0, pandas 3.0.3,
scikit-learn 1.9.0, Numba 0.65.1, XGBoost 3.3.0~\citep{chen2016xgboost},
LightGBM 4.6.0~\citep{ke2017lightgbm}, and shapiq
1.5.2~\citep{muschalik2024shapiq}.  Because the
Quadrature-TreeSHAP implementation~\citep{wettenstein2026quadrature} merged
into XGBoost 3.3.0\footnote{XGBoost pull request 12179:
\url{https://github.com/dmlc/xgboost/pull/12179}.} uses float32, every method in the
matched XGBoost comparison uses the same float32 data type.

\subsection{Data, models, and measurement protocol}

German Credit and Bank~\citep{uci_ml_repo}, Adult~\citep{kohavi1996scaling},
and Bike~\citep{fanaee2014event} were obtained from OpenML data IDs 31, 1461,
1590, and 42712, respectively.  Their targets were
\texttt{class}, \texttt{Class}, \texttt{class}, and \texttt{count}.
\mbox{COMPAS} used the ProPublica two-year-recidivism
release~\citep{angwin2016machine} with the published
two-year filtering, target \texttt{two\_year\_recid}, and features
\texttt{sex}, \texttt{age}, \texttt{age\_cat}, \texttt{race},
\texttt{juv\_fel\_count}, \texttt{juv\_misd\_count},
\texttt{juv\_other\_count}, \texttt{priors\_count},
\texttt{c\_charge\_degree}, \texttt{decile\_score}, and
\texttt{score\_text}.  California Housing
used \texttt{fetch\_california\_housing}~\citep{pedregosa2011scikit} and
target \texttt{MedHouseVal}~\citep{pace1997sparse}.  Numeric missing values
were median-filled and categorical columns were label-encoded by the
experiment loaders; California required no preprocessing.  The
numerical-accuracy evaluation also included the 891-record, nine-feature
Titanic benchmark with target
\texttt{survived}, obtained from the seaborn-data repository and processed
using the same missing-value and categorical encoding rules.  Its features
were \texttt{pclass}, \texttt{sex}, \texttt{age}, \texttt{sibsp},
\texttt{parch}, \texttt{fare}, \texttt{embarked}, \texttt{adult\_male}, and
\texttt{alone}.

Runtime experiments used 80/20 splits, stratified for classification, seeds
1--3, and five held-out records per model.

XGBoost used CPU histogram training, seed-matched
\texttt{random\_state}, \texttt{n\_jobs=1}, and log loss for classification.
LightGBM used 100 trees, maximum depth 6, at most 64 leaves,
learning rate 0.1, \texttt{min\_child\_samples=20}, seed-matched
\texttt{random\_state}, and \texttt{n\_jobs=1}.  ReTRY, MIMO, Per-index, and
Full M\"obius shared the same fitted model, flattened paths, output order, and
float32 weight tables.  All methods were timed from raw float32 instances;
for Quadrature, this includes conversion to the input matrix required by
XGBoost's CPU \texttt{pred\_interactions} path.

For single-instance timing, JIT compilation and reusable path metadata were
warmed before measurement; state construction, output allocation, and input
conversion remained inside each call.  The repeat count was doubled until
each adaptive timing block reached at least 1\,ms; three warmed blocks were
run, and their median per-call latency was retained.  Runtime ratios were
paired by dataset, model seed, and held-out
instance before cluster aggregation.  Whole-workload memory was measured in a
fresh process for each dataset--seed--method combination.  A parent process
sampled Linux resident memory every 1\,ms from post-model setup through method
warmup and execution; reported peak increments are relative to the common
post-model setup baseline.

\begin{table}[t]
\centering
\setlength{\tabcolsep}{4pt}
\begin{tabular}{lrrl}
\toprule
Dataset & $n$ & $d$ & Task\\
\midrule
German Credit & 1,000 & 20 & classification\\
Bank & 45,211 & 16 & classification\\
Adult & 48,842 & 14 & classification\\
Bike & 17,379 & 12 & regression\\
COMPAS & 6,172 & 11 & classification\\
California & 20,640 & 8 & regression\\
\bottomrule
\end{tabular}
\caption{Benchmark datasets, ordered by feature count.  $n$ is the corpus
size and $d$ the number of features.  XGBoost uses 100 trees, depth 6,
learning rate 0.1, and histogram training at $\ell=2$; this setting applies
to every matched XGBoost method.  The matched LightGBM experiments use the
settings stated above at $\ell=3$.  Model fitting is single-threaded.}
\label{tab:supp-datasets}
\end{table}

\begin{table}[t]
\centering
\setlength{\tabcolsep}{2.2pt}
\renewcommand{\arraystretch}{1.05}
\begin{tabular}{@{}llrrrr@{}}
\toprule
Method & Metric & $q=1$ & $q=2$ & $q=3$ & $q=5$\\
\midrule
ReTRY & ms & 0.1003 & 0.1003 & 0.1002 & 0.1018\\
\addlinespace[2pt]
Quadrature & Ratio & 6.85 & 12.50 & 19.37 & 33.45\\
\addlinespace[2pt]
MIMO & Ratio & 1.01 & 1.07 & 1.48 & 1.67\\
\addlinespace[2pt]
Per-index & Ratio & 1.23 & 2.47 & 3.71 & 6.06\\
\addlinespace[2pt]
Full M\"obius & Ratio & 11.73 & 12.29 & 12.86 & 13.65\\
\bottomrule
\end{tabular}
\caption{Cluster-balanced geometric-mean runtimes for 100-tree XGBoost at
$\ell=2$ on 24 threads, using one common ReTRY reference.  The table reports
$q\in\{1,2,3,5\}$; ratios divide paired method runtimes by ReTRY before
aggregation within $(\text{dataset},\text{seed})$ clusters.  ReTRY's latency
changes by only $1.5\%$ from $q=1$ to $q=5$.  For this table and all
appendix runtime tables, JIT
compilation and reusable metadata were warmed, whereas per-instance state
and output allocation remained inside timed calls.  Adaptive timing blocks
were repeated three times, and their median was reported.}
\label{tab:supp-query-runtime}
\end{table}

\begin{table}[t]
\centering
\footnotesize
\setlength{\tabcolsep}{2.5pt}
\begin{tabular}{lrrrrr}
\toprule
Dataset & ReTRY & MIMO & Per-index & Full M\"obius & Quadrature\\
\midrule
Bank & 91.5 & 239.1 & 47.5 & 34.9 & 1.1\\
Adult & 91.8 & 235.3 & 47.3 & 34.3 & 1.1\\
Bike & 92.3 & 233.9 & 47.0 & 36.5 & 1.9\\
COMPAS & 91.6 & 233.8 & 47.3 & 6.5 & 3.8\\
California & 91.6 & 233.6 & 46.8 & 7.6 & 2.3\\
\bottomrule
\end{tabular}
\caption{Peak incremental resident memory (MB) at $q=5$ for
Table~\ref{tab:supp-cohort-per-dataset}, as medians over three seeds.  Each
1,000-record cohort is sampled without replacement from the complete dataset
for these runtime and memory measurements.  Values measure the explainer's
whole working set above the post-model-setup baseline, not only compiled state.
MIMO uses about $2.6\times$ as much memory as ReTRY.  Every method with a
smaller footprint here is at least $5.5\times$ slower at $q=5$
(Table~\ref{tab:supp-cohort-per-dataset}).}
\label{tab:supp-cohort-memory-per-dataset}
\end{table}

\begin{table}[t]
\centering
\footnotesize
\setlength{\tabcolsep}{2.5pt}
\begin{tabular}{lrrrrrr}
\toprule
Dataset & $d$ & $h$ & Outputs & ReTRY & Full M\"obius & Ratio\\
\midrule
German Credit & 20 & 11 & 1351 & 63.3 & 189.7 & 3.00\\
Bank & 16 & 11 & 697 & 32.7 & 263.0 & 8.05\\
Adult & 14 & 11 & 470 & 22.0 & 155.4 & 6.88\\
Bike & 12 & 11 & 299 & 14.0 & 44.5 & 3.17\\
COMPAS & 11 & 9 & 232 & 9.1 & 17.5 & 1.93\\
California & 8 & 8 & 93 & 3.3 & 3.0 & 0.92\\
\bottomrule
\end{tabular}
\caption{Per-dataset compiled state for the setting of main-paper Figure~4,
in KiB per
record and as medians over three seeds.  German Credit uses its 200 held-out
records; each other dataset uses 1,000 held-out records.  $h$ is the realized
maximum path width; Outputs counts stored output vectors, and the ReTRY column
reports their padded runtime allocation at width $h+1$.  Ratio is Full
M\"obius divided by ReTRY.  The padded ReTRY allocation is smaller than Full
M\"obius on every dataset except California's compact support.  Across these
six datasets and Titanic, median compiled storage at the main-paper XGBoost
setting with $\ell=2$ was $2.160$\,KiB per record over five seeds,
$7.00\times$ the $0.309$\,KiB required for one scalar-index output on the same
support; both counts exclude model paths, scratch, and support indices.}
\label{tab:supp-depth-memory-per-dataset}
\end{table}

\begin{table}[t]
\centering
\footnotesize
\setlength{\tabcolsep}{2.5pt}
\begin{tabular}{lrrrr}
\toprule
& \multicolumn{2}{c}{$q{=}1$ (SII)} & \multicolumn{2}{c}{$q{=}2$ (SII\,+\,$k$-SII)}\\
\cmidrule(lr){2-3}\cmidrule(lr){4-5}
Dataset & ReTRY & TreeSHAP-IQ & ReTRY & TreeSHAP-IQ\\
\midrule
German Credit & 0.091 & 165.6 & 0.091 & 338.9\\
Bank & 0.100 & 325.6 & 0.100 & 659.2\\
Adult & 0.094 & 289.9 & 0.094 & 586.6\\
Bike & 0.107 & 404.0 & 0.109 & 815.6\\
COMPAS & 0.084 & 243.4 & 0.084 & 488.9\\
California & 0.110 & 428.6 & 0.111 & 862.8\\
\midrule
Pooled & 0.097 & 295.0 & 0.098 & 596.6\\
\bottomrule
\end{tabular}
\caption{Per-dataset version of the TreeSHAP-IQ~\citep{muschalik2024treeshapiq_supp}
comparison quoted in main-paper Section~5.1.  Values are in milliseconds.
The pooled row gives the cluster-balanced runtimes underlying the main-paper
comparison.  TreeSHAP-IQ was evaluated using the authors' official
implementation.  Its pooled runtime rises from 295.0 to 596.6 ms from $q=1$
to $q=2$, whereas ReTRY remains at 0.097--0.098 ms; thus the observed runtime
gap widens when a second index is requested.}
\label{tab:supp-treeshapiq-per-dataset}
\end{table}

\begin{table*}[t]
\centering
\begin{minipage}[t]{0.48\textwidth}
\centering
\begin{tabular}{lrrr}
\toprule
$S$ & $I_S^{\FSI}$ & $I_S^{\SII}$ & $I_S^{\SII}-I_S^{\FSI}$\\
\midrule
\texttt{hour}$\times$\texttt{workingday} &43.458&59.103&15.645\\
\texttt{hour}$\times$\texttt{feel\_temp} &59.312&68.650&9.339\\
\bottomrule
\end{tabular}
\caption{The displayed record of Figure~5, with order-3
contributions 15.431
and 9.278 to the two differences.  The record is
the first held-out row with \texttt{workingday}=1 and \texttt{hour}=18 (test
index 6, observed count 745, prediction 744.62).  The seed-0 XGBoost
regressor uses 80 trees, depth 4, learning rate 0.15, and single-threaded
fitting.  For the first pair, the
largest third-order source is
$U=\{\texttt{hour},\texttt{workingday},\texttt{feel\_temp}\}$ with
$m(U)=19.678$ and contributes $9.839$ to the SII--FSI difference.}
\label{tab:supp-bike-record}
\end{minipage}
\hfill
\begin{minipage}[t]{0.48\textwidth}
\centering
\setlength{\tabcolsep}{3pt}
\begin{tabular}{lrr}
\toprule
Index & Max. absolute error & Max. normalized error\\
\midrule
SII   & $6.409\times10^{-4}$ & $3.731\times10^{-6}$\\
FSI   & $4.883\times10^{-4}$ & $3.038\times10^{-6}$\\
$k$-SII & $5.798\times10^{-4}$ & $3.164\times10^{-6}$\\
BII   & $6.561\times10^{-4}$ & $4.073\times10^{-6}$\\
STII  & $5.035\times10^{-4}$ & $2.799\times10^{-6}$\\
\bottomrule
\end{tabular}
\caption{ReTRY numerical accuracy for 100-tree, depth-6 XGBoost at $\ell=2$.
The evaluation covers seven datasets, three seeds, and the first five held-out
records, giving 105 comparisons per index.  The reference is a division-free
Full M\"obius construction that shares model extraction and path factors with
ReTRY but not its cardinality-gap compilation or terminal contraction.
Normalized errors divide by the largest absolute reference output for the
corresponding index and instance.}
\label{tab:supp-accuracy-summary}
\end{minipage}
\end{table*}


\begin{table*}[t]
\centering
\setlength{\tabcolsep}{1.6pt}
\begin{tabular}{llrrrrrrrrrrrrrrr}
\toprule
& & \multicolumn{3}{c}{ReTRY (ms)} & \multicolumn{3}{c}{MIMO} & \multicolumn{3}{c}{Per-index} & \multicolumn{3}{c}{Full M\"obius} & \multicolumn{3}{c}{Quadrature}\\
\cmidrule(lr){3-5}\cmidrule(lr){6-8}\cmidrule(lr){9-11}\cmidrule(lr){12-14}\cmidrule(lr){15-17}
Trees & Dataset & $q{=}1$ & $q{=}2$ & $q{=}5$ & $q{=}1$ & $q{=}2$ & $q{=}5$ & $q{=}1$ & $q{=}2$ & $q{=}5$ & $q{=}1$ & $q{=}2$ & $q{=}5$ & $q{=}1$ & $q{=}2$ & $q{=}5$\\
\midrule
\multirow{6}{*}{10} & German Credit & 0.0445 & 0.0447 & 0.0457 & 0.85 & 1.14 & 2.20 & 0.87 & 1.78 & 4.44 & 4.16 & 5.35 & 8.92 & 2.57 & 10.08 & 17.65\\
 & Bank & 0.0480 & 0.0482 & 0.0492 & 0.91 & 1.21 & 2.25 & 0.95 & 1.96 & 4.81 & 2.57 & 2.91 & 4.13 & 6.96 & 5.07 & 17.29\\
 & Adult & 0.0450 & 0.0451 & 0.0455 & 0.87 & 1.16 & 2.23 & 0.89 & 1.80 & 4.55 & 2.26 & 2.49 & 3.23 & 3.58 & 10.19 & 67.72\\
 & Bike & 0.0442 & 0.0444 & 0.0448 & 0.91 & 1.22 & 2.27 & 0.95 & 1.90 & 4.77 & 2.14 & 2.31 & 2.84 & 2.75 & 29.13 & 37.20\\
 & COMPAS & 0.0368 & 0.0370 & 0.0373 & 0.93 & 1.22 & 2.26 & 0.97 & 1.96 & 4.88 & 2.05 & 2.16 & 2.49 & 6.53 & 8.88 & 30.90\\
 & California & 0.0469 & 0.0468 & 0.0471 & 0.95 & 1.27 & 2.33 & 0.99 & 2.03 & 5.11 & 1.63 & 1.71 & 1.95 & 5.19 & 10.62 & 25.90\\
\midrule
\multirow{6}{*}{100} & German Credit & 0.0930 & 0.0917 & 0.0932 & 0.89 & 0.98 & 1.37 & 1.12 & 2.23 & 5.42 & 11.19 & 12.18 & 14.48 & 7.19 & 8.33 & 26.74\\
 & Bank & 0.1015 & 0.1001 & 0.1012 & 0.97 & 1.05 & 1.68 & 1.18 & 2.32 & 5.91 & 13.39 & 13.95 & 15.90 & 9.46 & 11.56 & 37.57\\
 & Adult & 0.0974 & 0.0963 & 0.0963 & 0.95 & 1.02 & 1.60 & 1.17 & 2.34 & 5.57 & 11.51 & 12.45 & 13.98 & 5.43 & 18.16 & 26.99\\
 & Bike & 0.1076 & 0.1113 & 0.1114 & 0.99 & 1.12 & 1.87 & 1.23 & 2.46 & 6.26 & 15.98 & 16.01 & 18.09 & 6.56 & 15.67 & 38.78\\
 & COMPAS & 0.0841 & 0.0849 & 0.0852 & 1.03 & 1.06 & 1.51 & 1.28 & 2.55 & 6.28 & 7.88 & 8.19 & 8.85 & 5.57 & 13.25 & 25.92\\
 & California & 0.1119 & 0.1111 & 0.1120 & 1.29 & 1.18 & 2.11 & 1.45 & 3.01 & 7.10 & 12.03 & 12.43 & 12.53 & 7.69 & 10.51 & 51.41\\
\midrule
\multirow{6}{*}{500} & German Credit & 0.1358 & 0.1426 & 0.1373 & 0.96 & 1.12 & 1.83 & 1.13 & 2.19 & 5.48 & 22.28 & 22.22 & 24.56 & 10.48 & 16.46 & 64.45\\
 & Bank & 0.2287 & 0.2377 & 0.2315 & 1.00 & 1.17 & 2.34 & 1.15 & 2.35 & 6.05 & 34.03 & 33.66 & 35.74 & 10.85 & 24.87 & 40.97\\
 & Adult & 0.1965 & 0.1902 & 0.1862 & 0.96 & 1.14 & 2.21 & 1.08 & 2.29 & 6.03 & 21.44 & 22.75 & 24.86 & 13.19 & 17.83 & 57.66\\
 & Bike & 0.3361 & 0.3367 & 0.3324 & 1.04 & 1.24 & 2.48 & 1.21 & 2.45 & 6.35 & 37.80 & 38.29 & 40.20 & 8.61 & 17.37 & 51.83\\
 & COMPAS & 0.1437 & 0.1438 & 0.1435 & 1.05 & 1.23 & 2.30 & 1.29 & 2.61 & 6.69 & 18.11 & 18.51 & 19.55 & 12.67 & 21.23 & 54.19\\
 & California & 0.3591 & 0.3425 & 0.3525 & 1.34 & 1.27 & 2.44 & 1.39 & 2.77 & 7.30 & 18.08 & 18.24 & 18.56 & 9.34 & 14.35 & 41.11\\
\midrule
\multirow{6}{*}{1000} & German Credit & 0.1763 & 0.1736 & 0.1745 & 0.89 & 1.12 & 2.04 & 1.06 & 2.21 & 5.38 & 32.63 & 34.74 & 35.69 & 9.83 & 14.06 & 41.67\\
 & Bank & 0.4333 & 0.4070 & 0.4166 & 0.99 & 1.32 & 2.34 & 1.07 & 2.36 & 6.02 & 35.58 & 37.93 & 37.67 & 8.70 & 20.53 & 49.88\\
 & Adult & 0.3248 & 0.3292 & 0.3175 & 1.00 & 1.28 & 2.43 & 1.14 & 2.32 & 5.82 & 35.88 & 36.16 & 37.07 & 9.98 & 19.44 & 50.76\\
 & Bike & 0.6553 & 0.6284 & 0.6340 & 1.04 & 1.23 & 2.56 & 1.17 & 2.40 & 6.32 & 38.59 & 40.32 & 41.57 & 9.82 & 21.58 & 64.40\\
 & COMPAS & 0.2327 & 0.2490 & 0.2558 & 1.13 & 1.29 & 2.29 & 1.26 & 2.66 & 6.44 & 19.50 & 19.53 & 19.61 & 7.59 & 19.84 & 49.24\\
 & California & 0.7013 & 0.6798 & 0.6867 & 1.32 & 1.26 & 2.47 & 1.34 & 2.74 & 6.75 & 28.18 & 28.42 & 28.27 & 9.37 & 17.63 & 46.22\\
\bottomrule
\end{tabular}
\caption{Per-dataset runtimes for XGBoost at interaction order $\ell=2$, 24 threads.  ReTRY columns are its own median cost in milliseconds.  Every other column is that method's runtime divided by ReTRY's on the same (dataset, seed, instance) pairs, so values above one favour ReTRY.  ReTRY entries are medians over three seeds and five instances; ratio columns are cluster-balanced geometric means over the paired observations.  Models and data follow Table~\ref{tab:supp-datasets}; timing follows the protocol in Table~\ref{tab:supp-query-runtime}.  Quadrature repeats its SII request for each $q$.}
\label{tab:supp-xgboost-ell2-th24}
\end{table*}

\begin{table*}[t]
\centering
\setlength{\tabcolsep}{3.2pt}
\begin{tabular}{llrrrrrrrrrrrr}
\toprule
& & \multicolumn{3}{c}{ReTRY (ms)} & \multicolumn{3}{c}{MIMO} & \multicolumn{3}{c}{Per-index} & \multicolumn{3}{c}{Full M\"obius}\\
\cmidrule(lr){3-5}\cmidrule(lr){6-8}\cmidrule(lr){9-11}\cmidrule(lr){12-14}
Trees & Dataset & $q{=}1$ & $q{=}2$ & $q{=}5$ & $q{=}1$ & $q{=}2$ & $q{=}5$ & $q{=}1$ & $q{=}2$ & $q{=}5$ & $q{=}1$ & $q{=}2$ & $q{=}5$\\
\midrule
\multirow{6}{*}{100} & German Credit & 0.1356 & 0.1380 & 0.1409 & 0.62 & 0.70 & 0.94 & 0.76 & 1.51 & 3.65 & 4.98 & 5.38 & 6.87\\
 & Bank & 0.1296 & 0.1324 & 0.1386 & 0.79 & 0.96 & 1.54 & 0.94 & 1.95 & 5.07 & 10.60 & 10.96 & 12.33\\
 & Adult & 0.1169 & 0.1193 & 0.1215 & 0.84 & 0.98 & 1.63 & 1.03 & 2.02 & 5.10 & 10.42 & 10.82 & 12.60\\
 & Bike & 0.1131 & 0.1187 & 0.1171 & 0.95 & 1.08 & 1.93 & 1.13 & 2.15 & 5.49 & 12.73 & 12.65 & 14.35\\
 & COMPAS & 0.0912 & 0.0910 & 0.0921 & 0.90 & 0.98 & 1.41 & 1.13 & 2.28 & 5.52 & 6.15 & 6.47 & 7.44\\
 & California & 0.1040 & 0.1024 & 0.1030 & 1.09 & 1.24 & 1.93 & 1.27 & 2.58 & 6.37 & 9.43 & 9.62 & 10.05\\
\midrule
\multirow{6}{*}{1000} & German Credit & 0.2857 & 0.2906 & 0.2969 & 0.79 & 1.06 & 1.92 & 0.88 & 1.86 & 4.57 & 20.21 & 21.56 & 21.71\\
 & Bank & 0.5092 & 0.5067 & 0.5043 & 0.97 & 1.27 & 2.44 & 1.00 & 2.12 & 5.44 & 21.32 & 21.88 & 22.45\\
 & Adult & 0.4661 & 0.4806 & 0.4749 & 0.97 & 1.27 & 2.55 & 1.06 & 2.14 & 5.50 & 23.41 & 24.09 & 24.39\\
 & Bike & 0.4543 & 0.4525 & 0.4455 & 1.01 & 1.32 & 2.79 & 1.09 & 2.21 & 5.99 & 22.57 & 23.23 & 24.54\\
 & COMPAS & 0.2410 & 0.2403 & 0.2321 & 0.99 & 1.26 & 2.38 & 1.05 & 2.26 & 5.94 & 18.75 & 19.46 & 20.79\\
 & California & 0.4512 & 0.4459 & 0.4241 & 1.12 & 1.40 & 2.47 & 1.13 & 2.41 & 6.25 & 15.50 & 16.01 & 16.61\\
\bottomrule
\end{tabular}
\caption{Per-dataset runtimes for LightGBM at interaction order $\ell=3$, 24 threads.  Column definitions and aggregation follow Table~\ref{tab:supp-xgboost-ell2-th24}.  Apart from the listed tree count, model settings and data follow Table~\ref{tab:supp-datasets}; timing follows the protocol in Table~\ref{tab:supp-query-runtime}.}
\label{tab:supp-lightgbm-ell3-th24}
\end{table*}

\begin{table*}[t]
\centering
\setlength{\tabcolsep}{3.2pt}
\begin{tabular}{llrrrrrrrrrrrr}
\toprule
& & \multicolumn{3}{c}{ReTRY (ms)} & \multicolumn{3}{c}{MIMO} & \multicolumn{3}{c}{Per-index} & \multicolumn{3}{c}{Full M\"obius}\\
\cmidrule(lr){3-5}\cmidrule(lr){6-8}\cmidrule(lr){9-11}\cmidrule(lr){12-14}
Trees & Dataset & $q{=}1$ & $q{=}2$ & $q{=}5$ & $q{=}1$ & $q{=}2$ & $q{=}5$ & $q{=}1$ & $q{=}2$ & $q{=}5$ & $q{=}1$ & $q{=}2$ & $q{=}5$\\
\midrule
\multirow{6}{*}{10} & German Credit & 0.0448 & 0.0451 & 0.0461 & 0.87 & 1.16 & 2.23 & 0.89 & 1.81 & 4.52 & 4.12 & 5.17 & 8.13\\
 & Bank & 0.0481 & 0.0485 & 0.0490 & 0.91 & 1.21 & 2.23 & 0.94 & 1.91 & 4.80 & 2.57 & 2.90 & 4.13\\
 & Adult & 0.0448 & 0.0449 & 0.0454 & 0.87 & 1.17 & 2.25 & 0.89 & 1.81 & 4.59 & 2.28 & 2.50 & 3.24\\
 & Bike & 0.0444 & 0.0446 & 0.0449 & 0.90 & 1.21 & 2.26 & 0.94 & 1.88 & 4.74 & 2.13 & 2.30 & 2.83\\
 & COMPAS & 0.0370 & 0.0372 & 0.0374 & 0.93 & 1.22 & 2.27 & 0.96 & 1.94 & 4.88 & 2.03 & 2.13 & 2.48\\
 & California & 0.0471 & 0.0472 & 0.0474 & 0.94 & 1.26 & 2.31 & 0.99 & 2.15 & 5.10 & 1.62 & 1.70 & 1.93\\
\midrule
\multirow{6}{*}{100} & German Credit & 0.2911 & 0.2969 & 0.2925 & 0.91 & 1.17 & 2.21 & 0.93 & 1.98 & 4.99 & 3.93 & 4.68 & 6.71\\
 & Bank & 0.5283 & 0.5312 & 0.5283 & 0.90 & 1.14 & 2.06 & 0.92 & 1.89 & 4.73 & 2.58 & 2.84 & 3.61\\
 & Adult & 0.4241 & 0.4240 & 0.4246 & 0.95 & 1.19 & 2.16 & 0.96 & 2.00 & 5.01 & 2.71 & 3.00 & 3.76\\
 & Bike & 0.6798 & 0.6790 & 0.6806 & 0.93 & 1.19 & 2.15 & 0.95 & 1.96 & 4.91 & 2.54 & 2.68 & 3.06\\
 & COMPAS & 0.2597 & 0.2623 & 0.2611 & 0.96 & 1.20 & 2.15 & 0.98 & 2.07 & 5.26 & 2.57 & 2.65 & 2.93\\
 & California & 0.6638 & 0.6633 & 0.6615 & 0.93 & 1.19 & 2.11 & 0.95 & 2.02 & 4.91 & 2.07 & 2.10 & 2.14\\
\midrule
\multirow{6}{*}{500} & German Credit & 0.8869 & 0.8847 & 0.8936 & 0.95 & 1.20 & 2.13 & 0.96 & 1.97 & 4.88 & 3.46 & 3.86 & 4.95\\
 & Bank & 2.0800 & 2.0804 & 2.0788 & 0.94 & 1.18 & 2.06 & 0.96 & 1.95 & 4.84 & 3.65 & 3.75 & 4.10\\
 & Adult & 1.6722 & 1.6725 & 1.6733 & 0.95 & 1.19 & 2.06 & 0.97 & 1.96 & 4.88 & 2.58 & 2.68 & 2.97\\
 & Bike & 3.2502 & 3.2582 & 3.2480 & 0.93 & 1.19 & 2.12 & 0.95 & 1.92 & 4.79 & 3.95 & 3.99 & 4.08\\
 & COMPAS & 1.1048 & 1.1068 & 1.1059 & 0.95 & 1.18 & 2.01 & 0.97 & 1.96 & 4.89 & 2.42 & 2.46 & 2.58\\
 & California & 3.0337 & 3.0294 & 3.0284 & 0.94 & 1.20 & 2.07 & 0.97 & 1.96 & 4.89 & 2.20 & 2.21 & 2.24\\
\midrule
\multirow{6}{*}{1000} & German Credit & 1.1804 & 1.1746 & 1.1790 & 0.96 & 1.20 & 2.11 & 0.97 & 1.98 & 4.92 & 3.31 & 3.63 & 4.47\\
 & Bank & 4.0312 & 4.0282 & 4.0240 & 0.95 & 1.20 & 2.06 & 0.97 & 1.96 & 4.88 & 3.80 & 3.91 & 4.09\\
 & Adult & 3.0904 & 3.0875 & 3.0929 & 0.96 & 1.19 & 2.05 & 0.97 & 1.96 & 4.89 & 3.75 & 3.81 & 4.01\\
 & Bike & 6.5340 & 6.5267 & 6.5126 & 0.93 & 1.18 & 2.11 & 0.95 & 1.92 & 4.79 & 4.03 & 4.05 & 4.12\\
 & COMPAS & 2.0551 & 2.0503 & 2.1123 & 0.97 & 1.20 & 1.97 & 0.98 & 1.98 & 4.77 & 2.49 & 2.52 & 2.50\\
 & California & 5.7191 & 5.7205 & 5.7157 & 0.95 & 1.19 & 2.04 & 0.97 & 1.96 & 4.90 & 3.34 & 3.34 & 3.37\\
\bottomrule
\end{tabular}
\caption{Per-dataset runtimes for XGBoost at interaction order $\ell=2$, single-threaded.  Column definitions and aggregation follow Table~\ref{tab:supp-xgboost-ell2-th24}.  Apart from the listed tree count, model settings and data follow Table~\ref{tab:supp-datasets}; timing follows the protocol in Table~\ref{tab:supp-query-runtime}.  The table covers ReTRY, MIMO, Per-index, and Full M\"obius across all listed tree counts; the 100-tree Quadrature result is reported in main-paper Table~1.}
\label{tab:supp-xgboost-ell2-th1}
\end{table*}

\begin{table*}[t]
\centering
\setlength{\tabcolsep}{4.0pt}
\begin{tabular}{llrrrrrr}
\toprule
& & \multicolumn{2}{c}{$q{=}1$} & \multicolumn{2}{c}{$q{=}2$} & \multicolumn{2}{c}{$q{=}5$}\\
\cmidrule(lr){3-4}\cmidrule(lr){5-6}\cmidrule(lr){7-8}
Dataset & Method & ms & $\times$ & ms & $\times$ & ms & $\times$\\
\midrule
\multirow{5}{*}{Bank} & ReTRY & 131.1 & 1.00 & 127.9 & 1.00 & 130.2 & 1.00\\
 & MIMO & 126.4 & 0.96 & 137.1 & 1.07 & 212.1 & 1.63\\
 & Per-index & 149.9 & 1.14 & 294.3 & 2.30 & 722.0 & 5.54\\
 & Full M\"obius & 1383.9 & 10.56 & 1446.4 & 11.31 & 1672.5 & 12.84\\
 & Quadrature & 4823.9 & 36.80 & 6496.4 & 50.81 & 12517.6 & 96.13\\
\midrule
\multirow{5}{*}{Adult} & ReTRY & 117.0 & 1.00 & 119.9 & 1.00 & 121.2 & 1.00\\
 & MIMO & 113.4 & 0.97 & 128.1 & 1.07 & 189.5 & 1.56\\
 & Per-index & 136.6 & 1.17 & 272.7 & 2.27 & 671.6 & 5.54\\
 & Full M\"obius & 1147.2 & 9.80 & 1233.5 & 10.28 & 1453.0 & 11.99\\
 & Quadrature & 2607.8 & 22.28 & 3313.6 & 27.63 & 14280.1 & 117.82\\
\midrule
\multirow{5}{*}{Bike} & ReTRY & 145.8 & 1.00 & 146.1 & 1.00 & 145.8 & 1.00\\
 & MIMO & 146.6 & 1.01 & 167.4 & 1.15 & 258.9 & 1.78\\
 & Per-index & 172.1 & 1.18 & 345.4 & 2.36 & 821.3 & 5.63\\
 & Full M\"obius & 1799.6 & 12.34 & 1840.0 & 12.59 & 2053.6 & 14.08\\
 & Quadrature & 3031.4 & 20.79 & 3955.9 & 27.08 & 14988.2 & 102.80\\
\midrule
\multirow{5}{*}{COMPAS} & ReTRY & 103.4 & 1.00 & 103.4 & 1.00 & 103.9 & 1.00\\
 & MIMO & 102.7 & 0.99 & 109.4 & 1.06 & 149.1 & 1.44\\
 & Per-index & 125.5 & 1.21 & 251.2 & 2.43 & 612.9 & 5.90\\
 & Full M\"obius & 679.4 & 6.57 & 703.4 & 6.81 & 767.7 & 7.39\\
 & Quadrature & 2979.3 & 28.81 & 7514.4 & 72.71 & 7326.2 & 70.52\\
\midrule
\multirow{5}{*}{California} & ReTRY & 142.0 & 1.00 & 145.2 & 1.00 & 147.5 & 1.00\\
 & MIMO & 171.7 & 1.21 & 170.0 & 1.17 & 273.4 & 1.85\\
 & Per-index & 193.1 & 1.36 & 387.7 & 2.67 & 936.1 & 6.35\\
 & Full M\"obius & 1399.2 & 9.85 & 1413.9 & 9.74 & 1446.2 & 9.81\\
 & Quadrature & 2085.3 & 14.69 & 7887.6 & 54.32 & 16920.7 & 114.74\\
\bottomrule
\end{tabular}
\caption{Per-dataset version of main-paper Table~2 for 100-tree, depth-6
XGBoost at $\ell=2$ on 24 threads.  Each dataset contributes 1,000 distinct
records sampled without replacement from its complete corpus for this runtime
measurement.  The ms columns are cluster-balanced geometric means over three
seeds, and the $\times$ columns
divide each method's runtime by ReTRY's on the same dataset--seed pair, so
values above one favour ReTRY.  The corresponding five-dataset aggregate is
reported in main-paper Table~2.}
\label{tab:supp-cohort-per-dataset}
\end{table*}

\end{document}